\documentclass[10pt,twocolumn,letterpaper]{article}
\usepackage[T1]{fontenc}
\usepackage{iftex}
\usepackage[pagenumbers]{cvpr}
\usepackage{amsmath,amssymb}
\usepackage{booktabs}
\usepackage{graphicx}
\usepackage{seqsplit}
\newcommand{\ut}{Ultralytics Tracker\xspace}
\newcommand{\trans}{^{\mathsf T}}
\providecommand{\beginsupplement}{%
  \setcounter{section}{0}%
  \setcounter{table}{0}%
  \setcounter{figure}{0}%
  \setcounter{equation}{0}%
  \renewcommand{\thesection}{S\arabic{section}}%
  \renewcommand{\thetable}{S\arabic{table}}%
  \renewcommand{\thefigure}{S\arabic{figure}}%
  \renewcommand{\theequation}{S\arabic{equation}}%
  \renewcommand{\theHsection}{supp.\arabic{section}}%
  \renewcommand{\theHtable}{supp.\arabic{table}}%
  \renewcommand{\theHfigure}{supp.\arabic{figure}}%
  \renewcommand{\theHequation}{supp.\arabic{equation}}%
}

\definecolor{cvprblue}{rgb}{0.21,0.49,0.74}
\usepackage[breaklinks,colorlinks,allcolors=cvprblue]{hyperref}
\hypersetup{
  pdftitle={Ultralytics Tracker: Online Multi-Object Tracking with Detector-Native Appearance and Motion Uncertainty},
  pdfauthor={Glenn Jocher, Jing Qiu, Fatih Cagatay Akyon, Muhammet Esat Kalfaoglu, Mengyu Liu, Bowei Hou, Onuralp Sezer}
}

\title{Ultralytics Tracker: Online Multi-Object Tracking with Detector-Native Appearance and Motion Uncertainty}

\author{
Glenn Jocher \qquad Jing Qiu \qquad Fatih Cagatay Akyon \qquad Muhammet Esat Kalfaoglu \\
Mengyu Liu \qquad Bowei Hou \qquad Onuralp Sezer \\[6pt]
Ultralytics \\[-2pt]
{\small\texttt{\{glenn, jing, fatih, esat, mengyu, rick, onuralp\}@ultralytics.com}}
}

\newcommand{\openingplot}{%
  \centering
  \includegraphics[width=\linewidth]{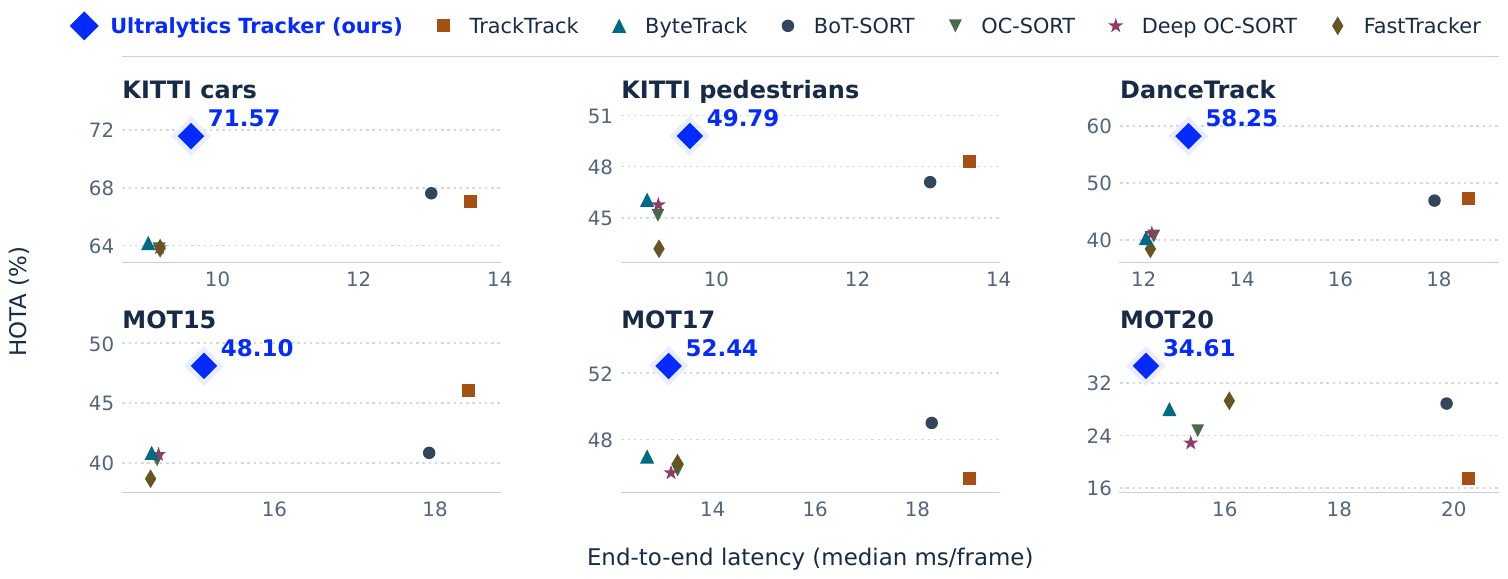}
  \caption{\textbf{Detection and association accuracy (HOTA) versus end-to-end frame latency.}
  \ut ranks first in HOTA in all six groups and achieves the lowest median latency on MOT20 (14.63 vs.\ 15.03\,ms for ByteTrack). Each panel compares all seven Ultralytics presets with YOLO26x at 1280 on RTX PRO 6000 Blackwell (\cref{tab:accuracy,tab:latency,sec:time}). Axis limits vary by panel.}
  \label{fig:latency_hota}
}

\begin{document}
\raggedbottom
\ifXeTeX
  \twocolumn[{%
    \maketitle
    \vspace{-16pt}
    \begin{minipage}{\textwidth}
      \begin{abstract}
\ut outperforms all nine competing configurations on both HOTA and IDF1 in all 66 settings with YOLO26m, l and x, and in 101 of 110 settings across all five COCO-trained YOLO26 sizes on 151 recordings from seven datasets (54 of 55 at size 1280). At sizes 640 and 1280, it leads mean HOTA (43.12 and 49.63), IDF1 (52.75 and 61.60), MOTA (42.28 and 51.92) and switch rate (13.87 and 16.01 per 1,000 true positives)---65.6\% fewer switches than BoT-SORT and 12.6\% fewer than TrackTrack. Combining detector-native 64-D P3 appearance and motion uncertainty with three-strip HSV color histograms, scene-whitened cosine occlusion rescue, ProbIoU OBB support, a density-scaled missed-track gate, age-undamped resting kinematics and a low-FPS evidence clock, its vertically integrated CUDA and sparse association pipeline averages 8.693\,ms/frame across 187 clip--model pairs on RTX PRO 6000 Blackwell (36.7\% faster than TrackTrack) and ranks fastest of all seven presets on MOT20 (14.625\,ms with YOLO26x; 5.983\,ms with YOLO26n). On unseen 2\,Hz WILDTRACK footage, it reaches 34.66 HOTA ($+6.31$ over TrackTrack) and 47.87 IDF1 ($+11.60$) at 24.07 switches/1k; across five 1--10\,Hz livestock and microscopy benchmarks, it reaches 92.4 HOTA on PigTracking ($+24.8$ over BoT-SORT), leads VISEM-Tracking across all four frame rates (93.9--95.9 HOTA), and achieves the fewest cow ID changes (86) and lowest swap rate (13.7/1k) on 1\,Hz MmCows.
\end{abstract}
\par
      \captionsetup{hypcap=false,type=figure}
      \openingplot
    \end{minipage}\par\vspace{9pt}
  }]
\else
  \maketitle
  \begin{abstract}
\ut outperforms all nine competing configurations on both HOTA and IDF1 in all 66 settings with YOLO26m, l and x, and in 101 of 110 settings across all five COCO-trained YOLO26 sizes on 151 recordings from seven datasets (54 of 55 at size 1280). At sizes 640 and 1280, it leads mean HOTA (43.12 and 49.63), IDF1 (52.75 and 61.60), MOTA (42.28 and 51.92) and switch rate (13.87 and 16.01 per 1,000 true positives)---65.6\% fewer switches than BoT-SORT and 12.6\% fewer than TrackTrack. Combining detector-native 64-D P3 appearance and motion uncertainty with three-strip HSV color histograms, scene-whitened cosine occlusion rescue, ProbIoU OBB support, a density-scaled missed-track gate, age-undamped resting kinematics and a low-FPS evidence clock, its vertically integrated CUDA and sparse association pipeline averages 8.693\,ms/frame across 187 clip--model pairs on RTX PRO 6000 Blackwell (36.7\% faster than TrackTrack) and ranks fastest of all seven presets on MOT20 (14.625\,ms with YOLO26x; 5.983\,ms with YOLO26n). On unseen 2\,Hz WILDTRACK footage, it reaches 34.66 HOTA ($+6.31$ over TrackTrack) and 47.87 IDF1 ($+11.60$) at 24.07 switches/1k; across five 1--10\,Hz livestock and microscopy benchmarks, it reaches 92.4 HOTA on PigTracking ($+24.8$ over BoT-SORT), leads VISEM-Tracking across all four frame rates (93.9--95.9 HOTA), and achieves the fewest cow ID changes (86) and lowest swap rate (13.7/1k) on 1\,Hz MmCows.
\end{abstract}

  \begin{figure*}[t]
    \openingplot
  \end{figure*}
\fi
\section{Introduction}
\label{sec:intro}

Two people cross in a crowd. A detector can locate both throughout the crossing while a tracker swaps their identities. On MOT17 with YOLO26x at 1280, \ut makes 229 identity switches against BoT-SORT's 498, a reduction of 54.0\%, and raises IDF1 from 57.47 to 63.79. What evidence can a single detector pass and the already-decoded video frame provide to keep identities intact across both high-frame-rate crowds and sparse, low-frame-rate cameras?

\begin{figure*}[t]
\centering
\includegraphics[width=\textwidth]{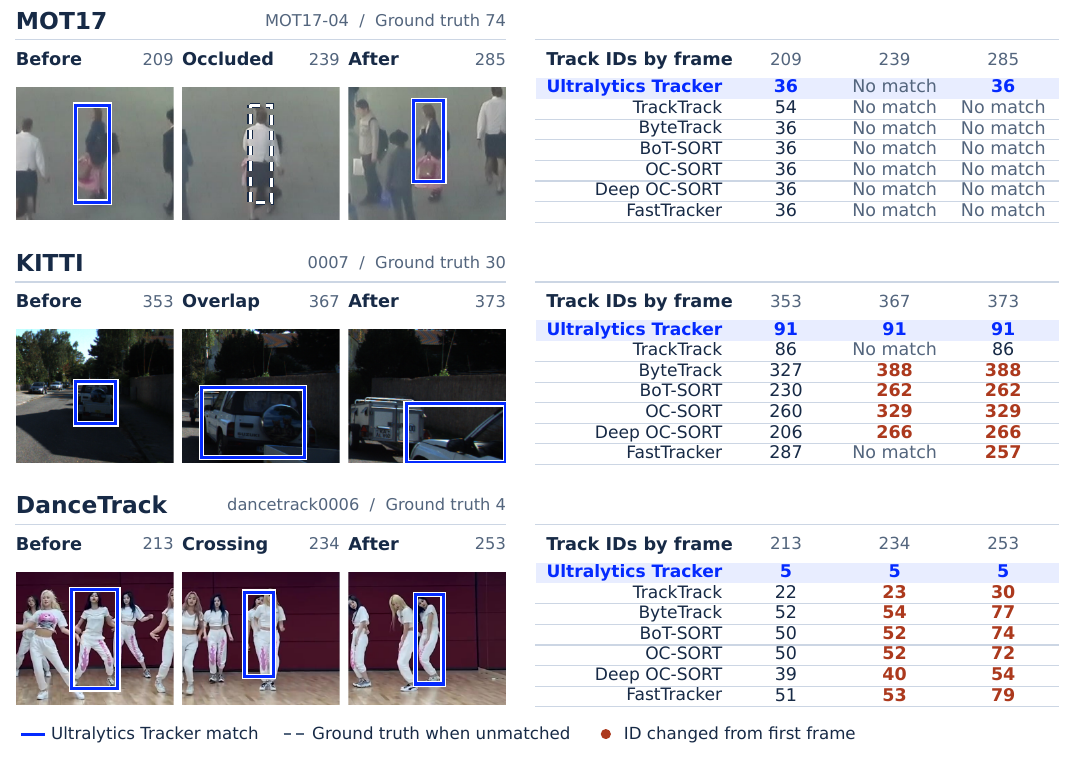}
\caption{\textbf{Selected identity tracks in three datasets.}
The filmstrips show \ut outputs with YOLO26x on MOT17~\cite{dendorfer2021motchallenge}, KITTI~\cite{geiger2012kitti}, and DanceTrack~\cite{sun2022dancetrack}. Each row reports the preset's ID at the same three frames, using the prediction with highest IoU to the annotated target if its IoU is at least 0.50.
\ut recovers its initial ID in the MOT17 example and keeps the same ID across all three frames in each of the KITTI and DanceTrack examples. At the final frame shown, all six baselines have no match in the MOT17 example, five switch IDs in KITTI, and all six switch IDs in DanceTrack. A dashed box shows the ground-truth location when \ut has no match.
Cropped and annotated frames from \href{https://motchallenge.net/data/MOT17/}{MOTChallenge} and \href{https://www.cvlibs.net/datasets/kitti/}{KITTI} are shared under \href{https://creativecommons.org/licenses/by-nc-sa/3.0/}{CC BY-NC-SA 3.0}. The \href{https://github.com/DanceTrack/DanceTrack}{DanceTrack} crops are shown for non-commercial research.}
\label{fig:tracking_examples}
\end{figure*}

\Cref{fig:tracking_examples} illustrates the problem. After an occlusion, several detections may fit the predicted motion. The tracker must recognize an object whose appearance has changed and distinguish it from similar neighbors. Equally challenging is the opposite regime encountered in agricultural monitoring, surveillance and microscopy: fixed cameras running at 1--2\,Hz where resting objects remain stationary across occasional missed detections while visually similar neighbors move nearby.

Ultralytics' earlier work on Minimum Separation Vector Mapping (MSVM) reconstructed 3D geometry from GPS-tagged video by tracking image points~\cite{jocher2014msvm}. The 2014 SPIE study discussed SIFT and SURF for local correspondence~\cite{lowe2004sift,bay2008surf}. A companion study used Kalman filtering for frame registration and propagated sensor uncertainty into 3D position estimates~\cite{dolloff2014video,kalman1960filter}. The archived MSVM code includes SURF and extended Kalman filtering~\cite{ultralyticsmsvmcode}. We apply both ideas to tracking, using local features to establish correspondence and uncertainty to judge the reliability of a prediction.

We model uncertainty in both geometry and appearance. A feature that has varied little on a track should provide stronger evidence than one that changes frequently. Its usefulness also depends on the scene. The color of a jersey may distinguish players on opposing teams but contribute little when two teammates cross.

The standard \texttt{model.track()} call gives us access to decoded boxes, coordinate transforms, the input frame and the feature maps that produced the detections. We exploit this vertical integration across preprocessing, NMS, feature extraction and tracking: single-frame CUDA inference letterboxes directly into pinned memory with bit-exact banded downscaling, optical-flow camera estimation overlaps asynchronously with inference, and both P3 features and lightweight image color statistics are reused for re-identification without a second neural encoder, an external crop pipeline or additional training.

The tracker combines two complementary zero-training appearance cues. First, it samples four quadrants from the finest P3 feature map already computed by YOLO, pooling directly to 64 dimensions on the inference device and storing a per-track mean and diagonal variance to compute a scene-relative Student-$t$ log-likelihood ratio that also rescues occluded tracks below the geometric score floor. Second, when an 8-bit image is available for axis-aligned detection, it extracts a 72-dimensional three-strip saturation-weighted Hellinger HSV histogram per box via wide-row SIMD \texttt{cv2.remap} and scores candidates using scene-whitened cosine similarity for both competitor suppression and post-occlusion rescue. Component ablations confirm that both cues reinforce one another across all six core datasets, contributing $+1.50$ IDF1 and $+0.91$ HOTA combined.

A detector or frame-rate change also changes the evidence available to the tracker. A COCO detector can miss most people in a dense crowd, whereas a detector fine-tuned on the crowd produces dense overlapping boxes that compete during suppression. At 1--2\,Hz, fixed temporal decay constants erase accumulated confirmation evidence between consecutive ticks and allow resting targets to expire during short occlusions. We address both regimes without adding configuration parameters: scene statistics regulate competition, pre-NMS proposal recovery and track confirmation; a density-scaled missed-track motion gate recovers fast occlusions in sparse scenes without crossing lanes in dense crowds; and age-undamped resting-target kinematics paired with a low-frame-rate evidence clock stabilize stationary tracks at 1--2\,Hz while remaining inactive at 30\,Hz.

We test the same fixed rules across seven datasets at two resolutions. Against nine alternative configurations, \ut leads HOTA and IDF1 together in all 66 settings for YOLO26m, l and x, 19 of 22 for YOLO26s and 16 of 22 for YOLO26n (101 of 110 overall, 54 of 55 at 1280). On unseen 2\,Hz WILDTRACK footage, \ut reaches 34.66 HOTA and 47.87 IDF1, outperforming every competing preset ($+6.31$ HOTA and $+11.60$ IDF1 over TrackTrack, the strongest alternative). Across five 1--10\,Hz livestock and microscopy benchmarks, it cuts swaps and identity changes sharply while raising HOTA across sparse frame rates.

\paragraph{Code and benchmarks.}
This paper evaluates \ut as shipped in \href{https://github.com/ultralytics/ultralytics/releases/tag/v8.4.263}{Ultralytics v8.4.263}~\cite{ultralytics2026software}. The \href{https://www.ultralytics.com/tracker\#benchmarks}{interactive benchmarks} compare accuracy and latency. \Cref{sec:repro,sec:additional} detail the evaluation protocol.

\section{Related Work}
\label{sec:related}

\paragraph{Assignment and weak detections.}
ByteTrack recovers tracks using low-confidence detections after associating high-confidence boxes~\cite{zhang2022bytetrack}. TrackTrack incorporates track-specific association and duplicate suppression at track initialization~\cite{shim2025tracktrack}. Akyon \etal used a Kalman-based tracker to boost detection confidence in video with fine-tuned YOLOv5~\cite{akyon2021trackboosting}. \ut also lets faint detections extend existing trajectories, while a scene-adapted confidence prior and temporal evidence govern confirmation.

\paragraph{Motion and appearance.}
BoT-SORT combines motion and appearance with camera-motion compensation~\cite{aharon2022botsort}. OC-SORT addresses prediction errors accumulated during occlusion by using observations to guide association and motion updates~\cite{cao2023ocsort}. Deep OC-SORT uses adaptive appearance integration~\cite{maggiolino2023deepocsort}, and FastTracker addresses occlusion and efficient online association~\cite{hashempoor2025fasttracker}. \ut draws on the same broad tracking-by-detection setting. Its appearance comes from the detection model, and its association score compares track-specific and scene-wide feature statistics.

\paragraph{Shared detection and appearance.}
Joint Detection and Embedding and FairMOT train a single network for both detection and identity embeddings~\cite{wang2020jde,zhang2021fairmot}. \ut uses the detection features already present in an existing YOLO checkpoint. It estimates the identity and background statistics online without an identity loss or additional network training. Upstream inference methods such as slicing can improve the detector's coverage of small objects~\cite{akyon2022sahi}. We evaluate full-frame inference so that the comparison reflects the trackers' behavior with the same detector.

\paragraph{Evaluation.}
IDF1 measures identity continuity using a trajectory-level matching objective~\cite{ristani2016identity}. HOTA balances detection and association over localization thresholds~\cite{luiten2021hota}. Both are reported because a tracker can recover more observations at the cost of more identity errors. We use the benchmark-specific evaluation protocols implemented in TrackEval~\cite{trackeval}.

\section{Method}
\label{sec:method}

At frame \(t\), a detector supplies bounding boxes (axis-aligned or oriented), class labels, confidence scores, the decoded image frame and the finest feature map when the backend exposes it. The tracker applies camera compensation and predicts its existing states, scores track--detection pairs using geometry, detector-native features and image color statistics, solves one-to-one assignments, and updates matched tracks.

\subsection{Detector-native and color appearance}

\paragraph{P3 quadrant descriptors.}
For a box \(B\), let \(p_r(B)\) be its four quadrant centers. We bilinearly sample the finest detection feature map, \(F_t\), at these points in the detector's input coordinates. Each of the four samples interpolates up to four neighboring cells, giving at most 16 cell contributions per box. Small boxes can share cells across samples. For checkpoints whose P3 channel count is divisible by 16, the predictor splits wide CUDA maps across the batch axis to parallelize \texttt{grid\_sample} across streaming multiprocessors, normalizes each point across channels, and pools adjacent channels into 16 groups per quadrant directly on the inference device (64 values per box, a \(4\times\) smaller host transfer than 256-D descriptors); the tracker then applies row-wise \(L_2\) normalization for scene-relative scoring:
\begin{equation}
  \begin{aligned}
  u_r &= \operatorname{norm}_2(F_t(p_r(B))),\\
  e &= \operatorname{norm}_2\!\left(\operatorname{Pool}_{64}([u_1;u_2;u_3;u_4])\right).
  \end{aligned}
  \label{eq:descriptor}
\end{equation}
Each normalization uses a numerical floor on the norm, and the 64-D pooling preserves the four spatial quadrants (16 pooled channels each). Sample coordinates are clamped to the feature-cell centers at the border using cached per-shape bounds. The PyTorch tracking callback reads the already-computed P3 tensor at the detection head, maps post-processed boxes into this feature grid on the inference device, and packs boxes and features into a single host transfer. A backend without native feature access falls back cleanly to image color and motion.

For the pooled descriptor \(e\), each identity maintains an appearance mean \(m\), a diagonal covariance \(\operatorname{diag}(v)\), and time \(t_a\) of its most recent trusted appearance update, keeping storage and candidate scoring \(O(D)\). During a gap, the predicted mean stays at \(m\), and each variance increases with elapsed time \(\delta_a=(t-t_a)/(1\,\mathrm{s})\). The scene maintains a running mean \(b\) and between-observation variance \(\hat{s}\) from trusted detections, with floors
\begin{align}
  s_k &= \max(\hat s_k, 0.08/D),\\
  \widetilde v_k &= \max\!\left(
       (1+\delta_a)\max(v_k,0.06/D),\,0.08s_k
       \right).
\end{align}
Using \(s_k\) and \(\widetilde v_k\) as squared scales of univariate Student-\(t\) densities with three degrees of freedom yields the per-channel log-likelihood ratio
\begin{align}
  \ell_k &=
  \tfrac12\log(s_k/\widetilde v_k) \nonumber\\
  &\quad + 2\left[
  \log\!\left(1+\frac{(e_k-b_k)^2}{3s_k}\right)
  -\log\!\left(1+\frac{(e_k-m_k)^2}{3\widetilde v_k}\right)
  \right].
  \label{eq:appearance}
\end{align}
Channel evidence is averaged within each quadrant and weighted by visibility, including proximity to image boundaries and overlap with a foreground detection of the same class. Let \(\bar\ell_{ij}\) be the aggregated evidence and \(s^{\rm geo}_{ij}\) the geometric score. For ambiguous pairs (multiple competing tracks or a missed track), we apply
\begin{equation}
  \Delta^{\rm P3}_{ij} =
  \begin{cases}
    \operatorname{clip}(0.5 + \bar\ell_{ij}, 0, 1) - 0.3, & s^{\rm geo}_{ij} \ge 0.20, \\
    \operatorname{clip}(\bar\ell_{ij}, 0, 0.7)\,e^{-a_i/2.5}, & s^{\rm geo}_{ij} < 0.20,
  \end{cases}
  \label{eq:p3rescue}
\end{equation}
adding \(0.4\,\Delta^{\rm P3}_{ij}\max(0.3, 1-\operatorname{IoU}_{ij})\) to the score. The second branch extends P3 rescue to targets re-appearing after longer occlusions whose geometric score has decayed below 0.20, while clamping at zero so unrelated detections never receive a constant positive offset.

\paragraph{Three-strip HSV color histograms and scene-whitened cosine.}
Detector features are trained for class invariance and can compress fine clothing or coat-color differences between individuals of the same class. When an 8-bit image is provided for axis-aligned detection, we sample a fixed \(12\times 6\) interior grid inside each box (covering \([0.08,0.92]\times[0.18,0.82]\) of box span to avoid background edges), convert the 72 sampled pixels to HSV in a single wide-row SIMD layout via \texttt{cv2.remap}, and partition them vertically into three equal strips of 24 pixels (head, torso and lower body for upright people). Each strip accumulates 8 Hue bins weighted by normalized saturation \(S/255\) via a 256-entry lookup table, 8 Saturation bins and 8 Value bins (72 dimensions total), followed by element-wise square root and \(L_2\) normalization (Hellinger kernel). Grayscale images are supported cleanly by expanding to three channels before conversion.

Each track updates an exponential moving average color vector \(h_i\), while the scene tracks a running background color mean \(b^{\rm col}\) and variance \(\hat s^{\rm col}\). For every gated pair with appearance history, we whiten each descriptor by the scene standard deviation \(\sigma_k = \sqrt{\max(\hat s_k, 0.08/D)}\) and compute the normalized cosine similarity \(r_{ij}\):
\begin{equation}
  \tilde h_i = \operatorname{norm}_2\!\left(\frac{h_i - b^{\rm col}}{\sigma}\right),\quad
  r_{ij} = \tilde h_i\trans \tilde d_j.
  \label{eq:whitened}
\end{equation}
When no image is available, \cref{eq:whitened} falls back automatically to the 64-dimensional pooled P3 descriptor with weight \(w_{\rm cos}=0.25\) instead of \(0.35\). We add
\begin{equation}
  w_{\rm cos}\bigl(r_{ij}-\max\{\max_k r_{ik},\,\max_l r_{lj}\}\bigr)
  + 0.50\,m_i\,e^{-a_i}\,[r_{ij}-0.30]_+
  \label{eq:rank}
\end{equation}
to the match score, where \(m_i\in\{0,1\}\) indicates a missed track and \(a_i\) is seconds since its last observation. The first term discounts non-mutual competitors without penalizing a mutual best match; the second term rescues occluded targets whose scene-whitened appearance strongly matches after a gap, while requiring \(r_{ij}>0.30\) so unrelated boxes receive zero boost.

\subsection{Motion, partial visibility and oriented boxes}

We track the center and log extent \(z=(x,y,\log w,\log h)\), with a velocity for each component and a \(2\times2\) position--velocity covariance per axis. For a frame interval \(\Delta\), exponentially damped velocity gives the transition
\begin{equation}
 A_\Delta=\begin{bmatrix}1 & a\\0 & d\end{bmatrix},
 \qquad d=e^{-\Delta/\tau},\quad a=\tau(1-d),
 \qquad \tau=2\,\mathrm{s},
 \label{eq:transition}
\end{equation}
and covariance prediction \(\widehat P=A_\Delta P A_\Delta\trans+Q_\Delta\). The base \(Q_\Delta\) integrates white acceleration over the damped transition, with center process noise driven by predicted extent, speed and a decaying innovation-residual term (\cref{sec:motionnoise}).

To compensate camera motion, the tracker fits a similarity transform to sparse optical flow at a maximum width of 208 pixels (up to 56 corners, refreshed every fifth frame or below 24 corners, requiring at least six matches and five inliers comprising \(\ge20\%\)). For partially visible axis-aligned detections, predicted edges extend truncated boxes and contribute edge-induced center--log-size covariance, retaining the stronger overlap and smaller center distance between raw and reconstructed boxes.

\paragraph{Oriented bounding boxes (OBB).}
When detections are oriented boxes \((x,y,w,h,\theta)\), each track stores \((w,h,\theta)\) alongside its center filter. Axis-aligned IoU is replaced throughout by probabilistic IoU (ProbIoU)~\cite{llerena2021probiou} for both association overlap and birth duplicate suppression, skipping axis-aligned truncation reconstruction, quadrant-visibility splitting and axis-aligned HSV strips while retaining rotated-quadrant P3 features and scene-whitened cosine scoring.

\subsection{Association, resting kinematics and track lifecycle}

\paragraph{Density-scaled missed gate and resting-target kinematics.}
We gate same-class pairs when IoU exceeds 0.10 or squared Mahalanobis center distance falls below a threshold \(g_i\):
\begin{equation}
  g_i = \begin{cases}
    49 - 24\rho, & m_i = 1 \text{ and } \Delta \le 0.3\,\mathrm{s}, \\
    25, & \text{otherwise},
  \end{cases}
  \label{eq:gate}
\end{equation}
widening the missed-track gate from \(5\sigma\) to \(7\sigma\) in sparse scenes at \(\ge3.3\)\,Hz to recover fast occlusions while preserving the tighter \(5\sigma\) gate in dense crowds (\(\rho\to 1\)) and at low frame rates. Cross-class pairs require IoU above 0.50.

At low frame rates (1--2\,Hz), stationary or resting targets (such as bedded livestock or standing pedestrians) suffer two failure modes: fixed temporal score decay expires them during brief detector dropouts, while large low-rate motion covariances let an inactive track jump onto an adjacent lookalike. For tracks with at least three hits, we undo the exponential velocity damping accumulated during unseen frames so lost moving targets are never misclassified as resting:
\begin{equation}
  \begin{aligned}
    v^{\rm raw}_i &= \frac{\|v_i\|_2}{\sqrt{w_i h_i}}\,e^{\min(60,\,a_i)/\tau},\\
    \kappa_i &= \mathbf{1}_{\text{hits}_i \ge 3}\bigl[1 - \min(1,\,v^{\rm raw}_i / 0.3)\bigr].
  \end{aligned}
  \label{eq:rest}
\end{equation}
The cap at 60\,s prevents float32 overflow while covering \(6\times\) the default 10\,s retention limit. For resting tracks (\(\kappa_i > 0\)), we scale both persistence and spatial locality by the frame interval so 30\,Hz tracking is virtually unaffected:
\begin{itemize}[leftmargin=*,nosep]
  \item \emph{Staleness decay:} geometric scores decay by \(\exp\!\bigl(-a_i(0.15 - 0.12\,\kappa_i\min(1,\Delta) + 0.2\rho)\bigr)\), preserving resting identities across multi-second gaps at 1--2\,Hz.
  \item \emph{Cross-target displacement penalty:} letting \(u_{ij}^2 = (\Delta x_{ij}/w_i)^2 + (\Delta y_{ij}/h_i)^2\), we subtract \(\kappa_i\min(1,\Delta)^2 \cdot \psi(u_{ij}^2)\) inside the quality exponent, where \(\psi(u^2)=5u^2\) for missed tracks and \(2.2\log(1+u^2)\) for active tracks. At 30\,Hz, \(\min(1,\Delta)^2\approx 10^{-3}\) is negligible; at 1\,Hz, it strongly prevents resting tracks from jumping onto neighboring targets.
\end{itemize}

For axis-aligned boxes we weight IoU by \((1+J_y)/2\) and combine it with the exponential geometric quality, confidence-change discount, appearance terms (\cref{eq:p3rescue,eq:rank}) and heading alignment on ambiguous pairs.

\paragraph{One-to-one assignment.}
Let \(c_j\) be a detection score, \(c_L\) the threshold for a trusted observation, \(c_B\) the prior for a new identity and \(c_0=\max(c_L,c_B)\). With \(\Delta\) in seconds we compute
\begin{equation}
 \begin{aligned}
 M &= \max\bigl(10^{-3},\sum_j c_j^2\bigr), \quad
 u = \min(1,10\Delta)^3,\\
 \rho &= \min(1,(M/24)^2)(1-u),\\
 W &= \sum_j [1-c_j/\max(c_0,10^{-8})]_+ .
 \end{aligned}
 \label{eq:crowd}
\end{equation}
Let \(s_{ij}\) denote the adjusted score, \(r_i=\exp(-a^{\rm rep}_i)\) (zero before the first report), and \(p_i=(1+r_i)(1+\bar c_i)/2\) for reported tracks or \(0.12\) for tentative tracks. Linear assignment maximizes total reward
\begin{equation}
 p_i(1+c_j)[s_{ij}-0.20+0.07r_i-0.04\rho m_i]_+
 \label{eq:compete}
\end{equation}
first on trusted observations and then on remaining tracks and weaker observations.

\paragraph{Two kinds of recovery.}
For axis-aligned detection the internal cutoff is the smaller of the requested confidence and 0.065. Observations below \(c_L\) can update motion for an established identity with a trusted observation in the past 0.25\,s, peak confidence \(\ge0.75\) and IoU \(\ge0.30\), without starting a track or appearing in output. Separately, when at least five detections remain and the detection limit has spare capacity, pre-NMS proposals above \(\max(0.25,c_L,\text{cutoff})\) that are mutual best same-class IoU matches with unmatched tracks reported in the past second are recovered for output and motion update (skipping appearance updates to avoid occluder contamination).

\paragraph{Low-FPS evidence clock, confirmation and output.}
A fixed exponential decay \(e^{-g/0.5}\) over inter-observation gap \(g\) erases 86\% of accumulated confirmation evidence between consecutive ticks at 1\,Hz (\(g=\Delta=1\,\mathrm{s}\)). We instead measure decay relative to the nominal frame interval when \(\Delta > 0.16\,\mathrm{s}\):
\begin{equation}
  \begin{aligned}
    E_t &= \exp\!\left(\frac{\max(0,\,\Delta - 0.16) - g}{0.5}\right) E_{t-g} \\
        &\quad + \beta\,\mathbf{1}_{c_j\ge c_L}\operatorname{clip}(m,-0.5,0.5).
  \end{aligned}
  \label{eq:evclock}
\end{equation}
At high frame rates (\(\Delta \le 0.16\,\mathrm{s}\)), \cref{eq:evclock} reduces identically to \(e^{-g/0.5}\); at 1\,Hz, consecutive observations retain their full evidence while missed frames still decay normally. To prevent single-frame low-FPS false alarms from confirming on two weak hits without hiding already-reported tracks, confirmation requires immediate high confidence (\texttt{fast}), prior reporting, three hits, or two hits with either \(\Delta \le 0.3\,\mathrm{s}\) or smoothed confidence above 0.60. Returning occluded tracks report immediately upon re-association without an extra pending delay.

For axis-aligned output boxes, we interpolate between the measured box and motion prediction with innovation-attenuated weight \(w_{\rm out} / (1 + 0.5\,\|\bar\nu_i\|_2^2)\), where \(\bar\nu_i\) is the track's smoothed normalized center innovation and \(w_{\rm out}\le 0.9\), keeping predictions responsive during abrupt turns while smoothing noisy detections.

\subsection{Vertically integrated execution}
\label{sec:systems}

Because \ut lives inside the same package as the detector and predictor, we optimize the full frame pipeline end-to-end without changing numerical behavior:
\begin{itemize}[leftmargin=*,nosep]
  \item \emph{Pinned direct letterboxing and banded downscaling.} Single-frame CUDA inference writes resized BGR frames directly into a device- and shape-keyed, CUDA-event-guarded pinned buffer (eliminating intermediate border copies) and uploads asynchronously via \texttt{non\_blocking=True}. When downscaling by a dyadic rational row ratio (\(h_0 > n_h\) with \(n_h/\gcd(h_0,n_h)\) a power of two, such as \(1080\to720\)), horizontal bands resize in parallel while staying bit-exact with single-threaded \texttt{cv2.resize}.
  \item \emph{Single-pass CUDA NMS and fused box conversion.} Single-label CUDA NMS computes per-anchor best scores and class indices in one reduction before gathering surviving boxes, avoiding a full-tensor transpose and second reduction, while \texttt{xywh2xyxy} uses fused \texttt{torch.sub}/\texttt{torch.add} kernels shared across the package.
  \item \emph{Asynchronous camera motion and SM-parallel P3 features.} Sparse optical flow always runs asynchronously on a worker thread during CUDA inference; the forward hook prepares the motion prior only when the GPU stream is still busy, avoiding stalls on lightweight detectors. P3 sampling parallelizes across SMs and pools directly to 64 dimensions on device.
  \item \emph{Sparse 1D association and SIMD color histograms.} Association evaluates only gated pairs on flat 1D arrays, skips isolated one-to-one non-missed cosine pairs (which contribute identically zero), resolves unambiguous solo pairs before invoking \texttt{linear\_sum\_assignment}, and prefilters pre-NMS recovery candidates in input coordinates before box rescaling.
\end{itemize}

\section{Experiments}
\label{sec:experiments}

\subsection{Protocol}

\begin{table*}[t]
\centering
\small
\setlength{\tabcolsep}{6pt}
\caption{\textbf{Tracking with the same five YOLO26 detectors across 11 benchmark groups.}
Each column averages 55 settings with equal weight. HOTA, IDF1 and MOTA are percentages. S/1k counts identity switches per 1,000 true positives. ReID enables native appearance features in three alternative presets. Bold marks the best mean in each column. Rows are ordered by mean HOTA across both input sizes.}
\label{tab:leaderboard}
\begin{tabular}{@{}lrrrrrrrr@{}}
\toprule
&\multicolumn{4}{c}{Input size 640}&\multicolumn{4}{c}{Input size 1280}\\
\cmidrule(lr){2-5}\cmidrule(l){6-9}
Tracker & HOTA $\uparrow$ & IDF1 $\uparrow$ & MOTA $\uparrow$ & S/1k $\downarrow$ & HOTA $\uparrow$ & IDF1 $\uparrow$ & MOTA $\uparrow$ & S/1k $\downarrow$ \\
\midrule
\textbf{Ultralytics Tracker (ours)} & \textbf{43.12} & \textbf{52.75} & \textbf{42.28} & \textbf{13.87} & \textbf{49.63} & \textbf{61.60} & \textbf{51.92} & \textbf{16.01} \\
BoT-SORT + ReID & 39.07 & 46.36 & 39.25 & 48.21 & 43.59 & 52.03 & 43.98 & 47.89 \\
BoT-SORT & 38.89 & 46.03 & 39.20 & 42.79 & 43.68 & 52.17 & 44.60 & 43.96 \\
ByteTrack & 34.99 & 41.81 & 35.30 & 67.35 & 39.16 & 47.38 & 40.02 & 68.21 \\
OC-SORT & 34.76 & 41.51 & 35.23 & 70.76 & 39.04 & 47.29 & 40.31 & 71.87 \\
Deep OC-SORT & 34.55 & 41.26 & 35.05 & 69.46 & 38.95 & 47.21 & 40.41 & 70.52 \\
Deep OC-SORT + ReID & 34.56 & 41.29 & 35.02 & 73.43 & 38.88 & 47.14 & 40.27 & 73.56 \\
TrackTrack & 33.65 & 37.71 & 31.47 & 15.54 & 39.72 & 45.95 & 39.97 & 18.64 \\
FastTracker & 34.62 & 41.03 & 35.07 & 72.25 & 38.58 & 46.38 & 39.47 & 73.85 \\
TrackTrack + ReID & 33.62 & 37.79 & 31.34 & 20.15 & 39.56 & 46.09 & 39.69 & 23.59 \\
\bottomrule
\end{tabular}
\end{table*}

\paragraph{Data.}
We evaluate 151 recordings from seven datasets. The labeled training splits of MOT15~\cite{lealtaixe2015mot15}, MOT17~\cite{dendorfer2021motchallenge}, MOT20~\cite{dendorfer2020mot20}, DanceTrack~\cite{sun2022dancetrack} and KITTI~\cite{geiger2012kitti} contribute 11, 7, 4, 40 and 21 sequences, respectively. We count each MOT17 recording once. We add two disjoint samples of 24 BDD100K validation videos each~\cite{yu2020bdd100k} and 20 crowded PersonPath22 recordings~\cite{shuai2022personpath}. Scoring cars and pedestrians separately in KITTI and each BDD100K sample gives 11 evaluation groups (\cref{sec:additional}). We used all seven datasets during development. MOT15 shares footage with MOT17 and KITTI.

\paragraph{Matched detectors.}
Every tracker uses the same COCO-trained YOLO26~\cite{jocher2026yolo26} checkpoints (n, s, m, l and x) at input sizes 640 and 1280. Each combination of checkpoint, input size and group defines one setting. We run \texttt{model.track()} from an empty state for each video at its source rate, with FP32, batch one, no class filter, external NMS at IoU 0.50 and \texttt{conf=0.10}. We score only outputs with an identity. For the ten-way replay we use the exact stored detections, P3 features, pre-NMS proposals, camera transforms and decoded-frame HSV color histograms; direct live-frame \texttt{model.track()} execution matches replay scores across all 83 development videos to within 0.000 points.

\paragraph{Competitors.}
We compare \ut with the six other Ultralytics presets and with three additional configurations that enable native re-identification in BoT-SORT, Deep OC-SORT and TrackTrack. The six alternatives disable appearance by default and specify a 30-frame buffer (\cref{tab:presets}). TrackTrack uses a second suppression pass. \ut uses detector features, frame HSV histograms, motion-only observations down to 0.065 and pre-NMS proposals. We retain each preset's access to evidence and test a restricted observation pool separately (\cref{sec:diagnostics}).

\paragraph{Scoring.}
TrackEval~\cite{trackeval} combines sequence statistics within each setting for HOTA~\cite{luiten2021hota}, IDF1~\cite{ristani2016identity} and MOTA~\cite{bernardin2008clear}. We divide identity switches by true positives in that setting and multiply by 1,000. We average settings equally and report score differences in percentage points. A joint win requires both HOTA and IDF1 to exceed the best alternative for each metric separately, before rounding. Repeated measurements share footage. Win counts describe coverage.

\subsection{Ten-way comparison}

\ut leads all four averages at both resolutions (\cref{tab:leaderboard}). At 1280 the nearest competitor on HOTA, IDF1 and MOTA is BoT-SORT, with margins of $+5.95$, $+9.43$ and $+7.32$ points. At 640 the nearest is BoT-SORT with native ReID, with margins of $+4.05$, $+6.39$ and $+3.03$ points. Across all 110 settings, \ut averages 14.94 identity switches per 1,000 true positives, 65.6\% below BoT-SORT's 43.38 and 12.6\% below TrackTrack's 17.09.

\paragraph{Per-setting results.}
Across the 110 settings in our matched ten-way replay (where competing presets also share quadrant P3 features and camera transforms), \ut ranks first in HOTA 101 times, IDF1 107 times, MOTA 72 times and switch rate 71 times, beating TrackTrack on both HOTA and IDF1 in all 110 settings. Even when the strongest competitor is selected independently for every setting and metric, the mean margins reach $+3.72$ HOTA and $+5.71$ IDF1. Joint HOTA and IDF1 wins reach 101 of 110: 47 of 55 at 640 and 54 of 55 at 1280 (all 66 of 66 with YOLO26m, l and x, 19 of 22 with YOLO26s, and 16 of 22 with YOLO26n). At 1280, \ut leads IDF1 in all 55 settings.

\paragraph{Transfer across model families.}
With YOLO11x and YOLO11n at 1280, \ut reaches 58.76 and 49.74 HOTA on BDD100K A cars, 52.87 and 42.86 HOTA on PersonPath22, and 35.70 and 33.94 HOTA on unseen 2\,Hz WILDTRACK, confirming that the tracker transfers cleanly beyond YOLO26 checkpoints.

\begin{table*}[t]
\centering
\small
\setlength{\tabcolsep}{4pt}
\caption{Accuracy on public labeled training splits used during \ut development. Cells show IDF1 / HOTA (\%). Higher is better for both. All presets use YOLO26x at size 1280, with tracker-specific candidate handling described in \cref{sec:experiments}.}
\label{tab:accuracy}
\begin{tabular}{lrrrrrr}
\toprule
Tracker & KITTI cars & KITTI pedestrians & DanceTrack & MOT15 & MOT17 & MOT20 \\
\midrule
\textbf{Ultralytics Tracker (ours)} & \textbf{87.33} / \textbf{71.57} & \textbf{70.10} / \textbf{49.79} & \textbf{62.13} / \textbf{58.25} & \textbf{63.25} / \textbf{48.10} & \textbf{63.79} / \textbf{52.44} & \textbf{50.22} / \textbf{34.61} \\
TrackTrack~\cite{shim2025tracktrack} & 81.21 / 67.07 & 67.69 / 48.31 & 43.14 / 47.33 & 58.89 / 46.02 & 55.04 / 45.61 & 16.46 / 17.39 \\
ByteTrack~\cite{zhang2022bytetrack} & 81.13 / 64.19 & 63.58 / 46.06 & 41.15 / 40.33 & 50.42 / 40.83 & 54.92 / 46.96 & 37.28 / 28.02 \\
BoT-SORT~\cite{aharon2022botsort} & 82.38 / 67.62 & 63.20 / 47.09 & 44.35 / 46.89 & 50.00 / 40.83 & 57.47 / 48.99 & 38.85 / 28.87 \\
OC-SORT~\cite{cao2023ocsort} & 80.32 / 63.78 & 61.60 / 45.15 & 42.30 / 40.64 & 49.91 / 40.25 & 54.21 / 46.13 & 32.30 / 24.72 \\
Deep OC-SORT~\cite{maggiolino2023deepocsort} & 80.29 / 63.86 & 63.19 / 45.76 & 43.15 / 41.10 & 50.67 / 40.69 & 54.19 / 45.97 & 29.37 / 22.85 \\
FastTracker~\cite{hashempoor2025fasttracker} & 80.74 / 63.83 & 58.48 / 43.19 & 38.70 / 38.40 & 46.89 / 38.66 & 54.19 / 46.55 & 39.30 / 29.28 \\
\bottomrule
\end{tabular}
\end{table*}

\begin{table*}[t]
\centering
\small
\caption{End-to-end latency with YOLO26x at 1280 in milliseconds per frame across all 83 sequences on RTX PRO 6000 Blackwell, summarized as the median of per-sequence medians. Bold marks the lowest value in each column. File decoding is excluded. All seven presets share the identical inference stack; \ut achieves the lowest median latency on MOT20 (\cref{sec:time}).}
\label{tab:latency}
\begin{tabular}{lrrrrr}
\toprule
Tracker & KITTI & DanceTrack & MOT15 & MOT17 & MOT20 \\
\midrule
\textbf{Ultralytics Tracker (ours)} & 9.623 & 12.910 & 15.123 & 13.138 & \textbf{14.625} \\
TrackTrack~\cite{shim2025tracktrack} & 13.588 & 18.601 & 18.412 & 19.019 & 20.256 \\
ByteTrack~\cite{zhang2022bytetrack} & \textbf{9.018} & \textbf{12.047} & 14.472 & \textbf{12.718} & 15.034 \\
BoT-SORT~\cite{aharon2022botsort} & 13.029 & 17.911 & 17.927 & 18.278 & 19.874 \\
OC-SORT~\cite{cao2023ocsort} & 9.172 & 12.203 & 14.540 & 13.314 & 15.528 \\
Deep OC-SORT~\cite{maggiolino2023deepocsort} & 9.177 & 12.165 & 14.558 & 13.185 & 15.406 \\
FastTracker~\cite{hashempoor2025fasttracker} & 9.187 & 12.135 & \textbf{14.459} & 13.313 & 16.080 \\
\bottomrule
\end{tabular}
\end{table*}

\begin{figure*}[t]
\centering
\includegraphics[width=\textwidth]{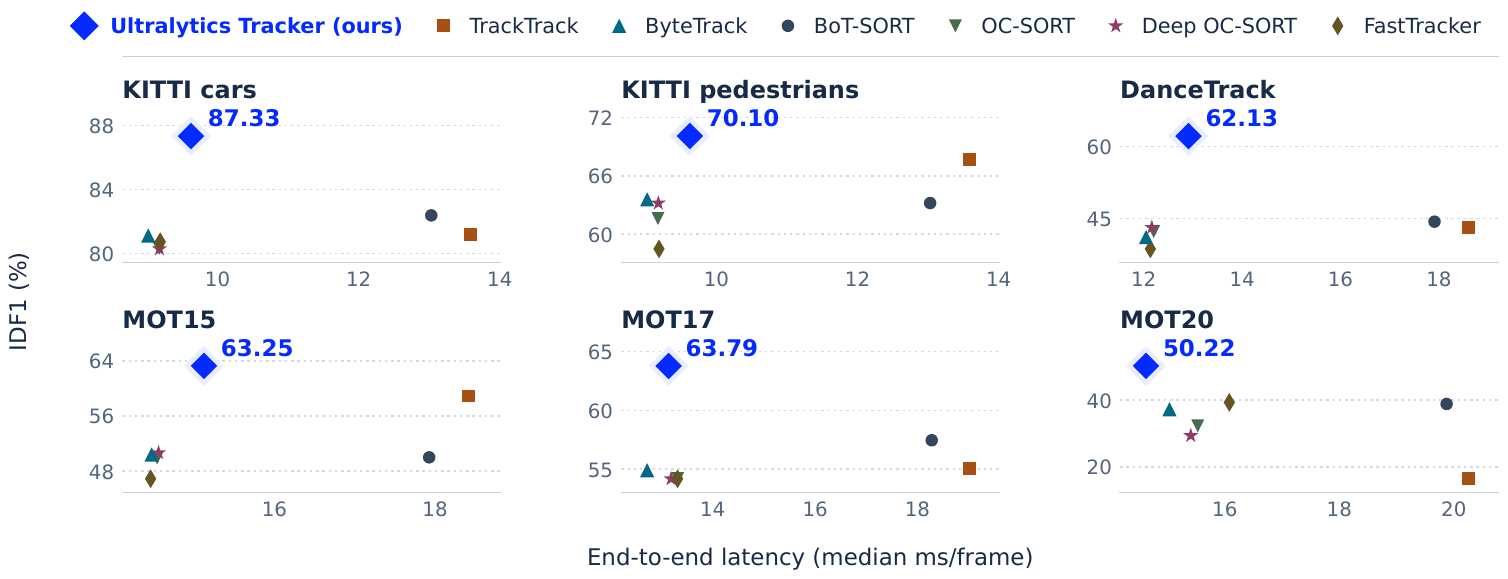}
\caption{\textbf{Identity preservation (IDF1) versus end-to-end frame latency with YOLO26x.}
Each panel shows IDF1 and matched RTX PRO 6000 Blackwell latency for all seven presets on the 83 sequences in \cref{fig:latency_hota} (\cref{tab:accuracy,tab:latency,sec:time}). \ut ranks first in IDF1 in all six groups and has the lowest median latency on MOT20. Axis limits vary by panel.}
\label{fig:latency_idf1}
\end{figure*}
\subsection{Accuracy across detector sizes at 1280}

\begin{table*}[t]
\centering
\small
\setlength{\tabcolsep}{5pt}
\caption{YOLO26n at size 1280 on the same development splits and presets as the YOLO26x comparison. Bold marks the best value for each metric. \ut leads all six benchmarks on both IDF1 and HOTA and has the lowest median latency on MOT20.}
\label{tab:nano}
\textbf{(a) Accuracy (IDF1 / HOTA, \%)}\par\smallskip
\begin{tabular}{@{}lrrrrrr@{}}
\toprule
Tracker & KITTI cars & KITTI pedestrians & DanceTrack & MOT15 & MOT17 & MOT20 \\
\midrule
\textbf{Ultralytics Tracker (ours)} & \textbf{81.09} / \textbf{64.15} & \textbf{66.16} / \textbf{46.19} & \textbf{51.86} / \textbf{46.11} & \textbf{68.69} / \textbf{51.07} & \textbf{57.98} / \textbf{47.04} & \textbf{46.48} / \textbf{31.69} \\
TrackTrack & 66.70 / 52.96 & 61.93 / 42.02 & 35.47 / 36.79 & 62.15 / 47.48 & 44.93 / 39.03 & 25.83 / 21.14 \\
ByteTrack & 76.95 / 60.19 & 60.53 / 43.43 & 31.73 / 31.63 & 56.81 / 44.65 & 50.21 / 42.21 & 35.85 / 26.83 \\
BoT-SORT & 79.16 / 64.03 & 63.38 / 46.13 & 35.19 / 36.73 & 56.06 / 44.19 & 53.05 / 44.16 & 37.83 / 27.95 \\
OC-SORT & 76.76 / 60.01 & 61.14 / 43.59 & 33.98 / 33.13 & 57.37 / 44.44 & 51.40 / 42.65 & 34.78 / 25.80 \\
Deep OC-SORT & 76.82 / 59.82 & 61.33 / 43.68 & 34.65 / 33.42 & 58.46 / 45.11 & 52.16 / 43.13 & 33.54 / 24.91 \\
FastTracker & 77.68 / 60.39 & 57.52 / 41.87 & 31.23 / 31.13 & 53.55 / 42.58 & 51.11 / 42.91 & 36.42 / 27.40 \\
\bottomrule
\end{tabular}
\par\medskip
\textbf{(b) End-to-end latency (median / p95, ms/frame)}\par\smallskip
\begin{tabular}{@{}lrrrrr@{}}
\toprule
Tracker & KITTI & DanceTrack & MOT15 & MOT17 & MOT20 \\
\midrule
\textbf{Ultralytics Tracker} & 5.035 / 5.173 & 5.578 / 6.329 & 5.468 / 5.566 & 5.560 / 6.387 & \textbf{5.983} / 6.423 \\
TrackTrack & 8.857 / 9.774 & 11.663 / 12.488 & 8.869 / 9.428 & 11.907 / 12.406 & 12.333 / 12.844 \\
ByteTrack & \textbf{4.350} / \textbf{4.508} & \textbf{4.674} / \textbf{4.784} & \textbf{4.774} / \textbf{4.874} & \textbf{4.907} / \textbf{5.193} & 6.170 / \textbf{6.306} \\
BoT-SORT & 8.434 / 9.162 & 11.032 / 11.714 & 8.267 / 8.774 & 11.125 / 11.643 & 11.672 / 12.248 \\
OC-SORT & 4.478 / 4.751 & 4.774 / 5.030 & 4.881 / 5.305 & 4.971 / 5.516 & 6.363 / 7.066 \\
Deep OC-SORT & 4.466 / 4.688 & 4.798 / 5.040 & 4.844 / 5.237 & 5.023 / 5.403 & 6.327 / 7.064 \\
FastTracker & 4.495 / 4.721 & 4.736 / 4.880 & 4.905 / 5.220 & 5.166 / 5.501 & 7.261 / 7.958 \\
\bottomrule
\end{tabular}
\end{table*}

\begin{table*}[t]
\centering
\small
\setlength{\tabcolsep}{5pt}
\caption{Effect of YOLO26 checkpoint size on MOT17 at size 1280. Each preset uses a fixed configuration across sizes. Bold marks the best tracker for each checkpoint and metric.}
\label{tab:size-sweep}
\textbf{(a) Accuracy (IDF1 / HOTA, \%)}\par\smallskip
\begin{tabular}{@{}lrrrrr@{}}
\toprule
Tracker & YOLO26n & YOLO26s & YOLO26m & YOLO26l & YOLO26x \\
\midrule
\textbf{Ultralytics Tracker (ours)} & \textbf{57.98} / \textbf{47.04} & \textbf{62.48} / \textbf{50.63} & \textbf{63.78} / \textbf{52.06} & \textbf{61.33} / \textbf{50.71} & \textbf{63.79} / \textbf{52.44} \\
TrackTrack & 44.93 / 39.03 & 51.65 / 43.35 & 53.84 / 45.20 & 51.58 / 43.85 & 55.04 / 45.61 \\
ByteTrack & 50.21 / 42.21 & 53.50 / 45.09 & 53.57 / 45.65 & 53.58 / 45.45 & 54.92 / 46.96 \\
BoT-SORT & 53.05 / 44.16 & 56.08 / 47.14 & 58.11 / 48.88 & 56.98 / 47.77 & 57.47 / 48.99 \\
OC-SORT & 51.40 / 42.65 & 53.17 / 44.91 & 54.72 / 46.20 & 54.22 / 45.60 & 54.21 / 46.13 \\
Deep OC-SORT & 52.16 / 43.13 & 53.20 / 44.72 & 54.98 / 46.14 & 53.89 / 45.05 & 54.19 / 45.97 \\
FastTracker & 51.11 / 42.91 & 52.67 / 44.64 & 53.76 / 46.01 & 53.37 / 45.39 & 54.19 / 46.55 \\
\bottomrule
\end{tabular}
\par\medskip
\textbf{(b) End-to-end latency (median / p95, ms/frame)}\par\smallskip
\begin{tabular}{@{}lrrrrr@{}}
\toprule
Tracker & YOLO26n & YOLO26s & YOLO26m & YOLO26l & YOLO26x \\
\midrule
\textbf{Ultralytics Tracker} & 5.560 / 6.387 & 6.083 / 6.655 & 7.798 / 8.535 & 9.453 / 10.135 & 13.138 / 13.963 \\
TrackTrack & 11.907 / 12.406 & 12.096 / 12.580 & 13.271 / 13.800 & 15.072 / 15.426 & 19.019 / 19.526 \\
ByteTrack & \textbf{4.907} / \textbf{5.193} & \textbf{5.644} / \textbf{5.781} & \textbf{7.478} / \textbf{7.678} & \textbf{9.063} / \textbf{9.354} & \textbf{12.718} / \textbf{13.072} \\
BoT-SORT & 11.125 / 11.643 & 11.550 / 11.825 & 12.898 / 13.180 & 14.525 / 14.799 & 18.278 / 18.882 \\
OC-SORT & 4.971 / 5.516 & 5.923 / 6.471 & 7.929 / 8.587 & 9.267 / 9.793 & 13.314 / 13.922 \\
Deep OC-SORT & 5.023 / 5.403 & 5.798 / 6.341 & 7.733 / 8.421 & 9.175 / 9.803 & 13.185 / 13.782 \\
FastTracker & 5.166 / 5.501 & 5.995 / 6.586 & 8.037 / 8.534 & 9.540 / 10.178 & 13.313 / 13.961 \\
\bottomrule
\end{tabular}
\end{table*}

\Cref{tab:accuracy,tab:nano} show the largest and smallest detectors. With YOLO26x on MOT17, \ut scores 63.79 IDF1 and 52.44 HOTA, while BoT-SORT scores 57.47 and 48.99. On DanceTrack, \ut reaches 62.13 IDF1 and 58.25 HOTA, compared with TrackTrack's 43.14 and 47.33. On MOT20, YOLO26x reaches 50.22 IDF1 and 34.61 HOTA, while YOLO26n reaches 46.48 and 31.69. On KITTI cars with YOLO26x, \ut reaches 87.33 IDF1 and 71.57 HOTA ($+4.95$ IDF1 / $+3.95$ HOTA over BoT-SORT). Across all five YOLO26 checkpoint sizes on MOT17 (\cref{tab:size-sweep}), \ut leads both IDF1 and HOTA at every size from nano through extra-large.

With YOLO26n (\cref{tab:nano}), \ut leads all six benchmarks on both IDF1 and HOTA against the six baseline presets, outperforming BoT-SORT on KITTI cars (64.15 vs.\ 64.03 HOTA; 81.09 vs.\ 79.16 IDF1), MOT15 (68.69 IDF1 / 51.07 HOTA) and DanceTrack (51.86 IDF1 / 46.11 HOTA). On the two BDD100K samples at 1280, mean HOTA margins over the best of nine alternatives in our matched ten-way replay reach $+3.71$ and $+5.07$ points for cars and $+10.83$ and $+9.78$ points for pedestrians; on PersonPath22 the margins reach $+2.67$ HOTA and $+5.49$ IDF1 (\cref{tab:development}).

\subsection{Component diagnostics}
\label{sec:diagnostics}

\begin{table*}[t]
\centering
\small
\setlength{\tabcolsep}{3.5pt}
\caption{YOLO26x component diagnostics at size 1280 on identical detector outputs, frames and camera transforms. Entries give IDF1 / HOTA (\%). The common pool contains only post-NMS detections scoring above 0.10. Both native P3 features and HSV color histograms contribute complementary gains across all six groups.}
\label{tab:diagnostics}
\begin{tabular}{@{}lrrrrrr@{}}
\toprule
Variant & KITTI cars & KITTI pedestrians & DanceTrack & MOT15 & MOT17 & MOT20 \\
\midrule
\textbf{Ultralytics Tracker} & 87.33 / 71.57 & 70.10 / 49.79 & 62.13 / 58.25 & 63.25 / 48.10 & 63.79 / 52.44 & 50.22 / 34.61 \\
Appearance disabled (no P3, no HSV) & 86.68 / 71.31 & 69.50 / 49.50 & 59.35 / 56.20 & 60.90 / 46.61 & 62.42 / 51.63 & 48.98 / 34.03 \\
No HSV color appearance (P3 only) & 87.24 / 71.51 & 70.01 / 49.92 & 59.53 / 55.70 & 61.83 / 47.37 & 63.15 / 52.02 & 49.79 / 34.37 \\
No P3 features (HSV color only) & 87.06 / 71.50 & 70.01 / 49.74 & 60.87 / 57.43 & 62.16 / 47.61 & 63.54 / 52.26 & 49.65 / 34.30 \\
No appearance aging & 87.19 / 71.49 & 70.05 / 49.74 & 62.10 / 58.30 & 63.45 / 48.16 & 63.95 / 52.43 & 50.26 / 34.63 \\
Candidate cutoff 0.10 & 87.14 / 71.56 & 70.07 / 49.79 & 62.18 / 58.47 & 61.99 / 47.53 & 64.48 / 52.81 & 49.23 / 33.95 \\
No overlap recovery & 87.35 / 71.58 & 70.09 / 49.77 & 62.18 / 58.37 & 62.97 / 47.98 & 63.66 / 52.35 & 50.21 / 34.61 \\
Common pool & 87.15 / 71.57 & 70.07 / 49.77 & 61.93 / 58.16 & 62.06 / 47.44 & 64.46 / 52.73 & 49.23 / 33.95 \\
Common pool, no appearance & 86.62 / 71.34 & 68.93 / 49.29 & 60.37 / 56.83 & 59.43 / 45.97 & 62.67 / 51.84 & 47.80 / 33.28 \\
No heading & 88.33 / 71.96 & 70.30 / 50.06 & 59.84 / 56.37 & 62.25 / 47.34 & 63.75 / 52.32 & 50.12 / 34.66 \\
No relative cosine term & 87.67 / 71.68 & 69.90 / 49.80 & 61.86 / 57.35 & 60.97 / 46.63 & 62.26 / 51.59 & 49.65 / 34.28 \\
No output smoothing & 86.75 / 70.89 & 68.84 / 48.88 & 61.53 / 58.26 & 62.03 / 47.21 & 62.84 / 51.64 & 49.46 / 34.13 \\
\bottomrule
\end{tabular}
\end{table*}

For each of the 83 development videos with YOLO26x at 1280 we replay the identical detections, features, frames and camera transforms with individual components disabled (\cref{tab:diagnostics}). Disabling appearance (both P3 and HSV) reduces mean IDF1 by 1.50 points ($66.14 \to 64.64$) and mean HOTA by 0.91 points ($52.46 \to 51.55$), with strictly positive appearance gains on all six groups: $+2.78$ IDF1 / $+2.05$ HOTA on DanceTrack, $+2.35$ / $+1.49$ on MOT15, $+1.37$ / $+0.81$ on MOT17, $+1.24$ / $+0.58$ on MOT20, $+0.65$ / $+0.26$ on KITTI cars and $+0.60$ / $+0.29$ on KITTI pedestrians.

Disabling HSV color alone costs 0.88 IDF1 and 0.65 HOTA (most notably 2.60 IDF1 / 2.55 HOTA on DanceTrack and 1.42 / 0.73 on MOT15), while disabling P3 features alone costs 0.59 IDF1 and 0.32 HOTA, confirming that the two cues are complementary. Removing the scene-whitened relative cosine term costs 0.76 IDF1 and 0.57 HOTA; removing heading information costs 0.37 IDF1 and 0.34 HOTA; and returning unsmoothed boxes costs 0.90 IDF1 and 0.63 HOTA.

Restricting \ut to post-NMS boxes above 0.10 (the common pool in \cref{tab:diagnostics}) retains 65.82 mean IDF1 and 52.27 mean HOTA, demonstrating that the gains stem primarily from improved appearance and association rather than low-confidence candidate access.

\subsection{Transfer to specialized detectors}
\label{sec:transfer}

\begin{table*}[t]
\centering
\small
\setlength{\tabcolsep}{3.3pt}
\caption{Tracking transfer with COCO and fine-tuned YOLO26 detectors (\cref{sec:specialists}). Each row averages five sizes at two inference resolutions. Clips are held out of detector fitting; later frames come from the same recordings. $\Delta$H, $\Delta$I and $\Delta$M report margins over the strongest of nine competing configurations per setting and metric, and $W$ counts joint HOTA and IDF1 wins out of ten. Because the 55 fine-tuned weights were deleted after evaluation, these rows reflect detector-native P3 features prior to adding HSV color histograms; adding HSV raises COCO DanceTrack and SportsMOT scores further (\cref{sec:transfer}).}
\label{tab:transfer}
\begin{tabular}{@{}lrrrrrrrrrrrrrr@{}}
\toprule
&\multicolumn{7}{c}{COCO checkpoint}&\multicolumn{7}{c}{Fine-tuned checkpoint}\\
\cmidrule(lr){2-8}\cmidrule(lr){9-15}
Evaluation & H & I & M & $\Delta$H & $\Delta$I & $\Delta$M & $W$ & H & I & M & $\Delta$H & $\Delta$I & $\Delta$M & $W$ \\
\midrule
MOT17 clips & 45.50 & 54.22 & 41.78 & +1.57 & +2.18 & -0.57 & 8 & 29.78 & 33.77 & 22.66 & -0.41 & -1.05 & -1.05 & 1 \\
MOT17 later & 48.22 & 56.46 & 41.12 & +1.16 & +1.51 & +0.07 & 8 & 54.72 & 66.30 & 53.82 & +0.52 & +0.99 & +0.68 & 8 \\
\midrule
MOT20 clips & 22.70 & 30.52 & 22.13 & +1.63 & +4.08 & +1.69 & 8 & 38.62 & 49.87 & 47.65 & +1.71 & +3.80 & -0.31 & 9 \\
MOT20 later & 22.80 & 30.11 & 21.35 & +2.24 & +4.74 & +2.38 & 9 & 64.15 & 79.86 & 83.36 & +1.44 & +2.32 & +1.59 & 10 \\
\midrule
KITTI cars, clips & 66.15 & 82.21 & 73.24 & +1.67 & +2.56 & -1.80 & 7 & 64.95 & 79.42 & 67.69 & +0.99 & +1.06 & -1.21 & 10 \\
KITTI cars, later & 66.59 & 82.12 & 73.75 & +1.91 & +3.57 & -2.92 & 8 & 72.22 & 85.32 & 76.91 & +1.97 & +1.74 & -1.67 & 10 \\
KITTI people, clips & 46.39 & 66.02 & 46.62 & +0.75 & +2.37 & +1.34 & 9 & 41.31 & 60.48 & 45.08 & +0.50 & +1.43 & -0.28 & 9 \\
KITTI people, later & 51.68 & 70.87 & 54.14 & +1.49 & +2.30 & +1.34 & 10 & 50.35 & 68.91 & 56.67 & +0.40 & +1.22 & +0.55 & 5 \\
\midrule
SportsMOT & 53.86 & 57.26 & 51.00 & +2.52 & +4.97 & -6.66 & 7 & 68.21 & 71.42 & 91.04 & +2.27 & +3.97 & +1.04 & 10 \\
DanceTrack & 48.95 & 53.26 & 76.69 & +4.39 & +7.84 & -0.06 & 10 & 47.49 & 50.80 & 77.81 & +2.14 & +5.26 & +0.91 & 9 \\
\midrule
Mean or count & 47.28 & 58.30 & 50.18 & +1.93 & +3.61 & -0.52 & 84 & 53.18 & 64.62 & 62.27 & +1.15 & +2.07 & +0.02 & 81 \\
\bottomrule
\end{tabular}
\end{table*}

To examine whether tracker rankings hold when detectors are domain-adapted, \cref{tab:transfer} reports 55 specialized-detector evaluations alongside matched COCO runs (\cref{sec:specialists}). Because the 55 fine-tuned weights were deleted after evaluation, \cref{tab:transfer} reflects the detector-native P3 configuration without HSV color histograms, where \ut wins 84 of 100 COCO settings and 81 of 100 fine-tuned settings jointly on HOTA and IDF1 over all nine competing configurations ($+1.93$ / $+3.61$ and $+1.15$ / $+2.07$ mean HOTA / IDF1 margins). Adding HSV color histograms raises COCO validation scores further: on DanceTrack validation with COCO YOLO26x at 1280, \ut reaches 59.42 HOTA and 63.97 IDF1 (YOLO26n: 44.86 HOTA; YOLO26m: 55.55; segmentation: 58.48; pose: 47.83), and on SportsMOT validation with COCO YOLO26x at 1280 it reaches 55.74 HOTA and 55.92 IDF1.

\subsection{Generalization, low-FPS regimes and deployment}

\begin{table*}[t]
\centering
\scriptsize
\setlength{\tabcolsep}{3.0pt}
\caption{\textbf{Low-frame-rate and resting-target benchmarks across livestock and microscopy footage.}
MmCows runs YOLO26l-seg at 1920 on two 30-minute 1\,Hz barn recordings (2,822 ground-truth boxes), reporting emitted IDs, short tracks ($\le$2 frames), cow ID changes, coverage and swaps (per 1k matches). 8-Calves real-det runs YOLO26s-seg on a 10-minute clip at 1--10\,Hz; PigTracking, 8-Calves box-only and VISEM-Tracking evaluate association on ground-truth boxes without image cues. Bold marks the best result per metric. On MmCows, TrackTrack emits the fewest IDs by dropping coverage to 62.2\%, whereas \ut achieves the fewest ID changes, fewest swaps and lowest swap rate.}
\label{tab:lowfps}
\begin{tabular}{@{}llrrrrr@{}}
\toprule
Benchmark & Metric & ByteTrack & BoT-SORT & OC-SORT & TrackTrack & \textbf{Ours} \\
\midrule
MmCows (1\,Hz, real det) & Total IDs / $\le$2f tracks $\downarrow$ & 304 / 63 & 266 / 59 & 229 / 52 & \textbf{129} / \textbf{3} & 196 / 34 \\
MmCows (1\,Hz, real det) & ID changes $\downarrow$ / Coverage $\uparrow$ & 143 / 72.9\% & 108 / \textbf{74.0\%} & 114 / 72.7\% & 96 / 62.2\% & \textbf{86} / 69.7\% \\
MmCows (1\,Hz, real det) & Raw swaps (rate/1k) $\downarrow$ & 33 (16.1) & 30 (14.4) & 40 (19.5) & 29 (16.5) & \textbf{27} (\textbf{13.7}) \\
\midrule
8-Calves (real det) & HOTA 1/2/5/10\,Hz $\uparrow$ & 22.3/24.8/23.5/23.5 & 24.4/24.7/\textbf{26.5}/25.0 & \textbf{25.7}/\textbf{25.1}/25.9/26.3 & 19.7/24.0/23.3/23.3 & 19.1/20.9/23.0/\textbf{27.1} \\
PigTracking (1\,Hz, box) & Swaps/Chg $\downarrow$ / HOTA $\uparrow$ & 122/365 / 50.7 & 119/270 / 67.6 & 78/179 / 57.0 & 140/687 / 51.4 & \textbf{19}/\textbf{39} / \textbf{92.4} \\
8-Calves (box-only) & HOTA 1/2/5/10\,Hz $\uparrow$ & 27.2/34.2/53.5/66.7 & 33.6/48.6/59.0/\textbf{69.7} & 30.3/41.4/51.3/\textbf{69.7} & 24.6/37.1/40.9/52.8 & \textbf{50.9}/\textbf{59.7}/\textbf{65.2}/69.3 \\
VISEM-Tracking (box) & HOTA 1/2/5/10\,Hz $\uparrow$ & 76.9/80.6/85.3/89.2 & 78.4/81.9/86.5/90.4 & 76.9/80.6/85.6/89.5 & 76.8/80.1/84.5/88.5 & \textbf{93.9}/\textbf{94.7}/\textbf{95.3}/\textbf{95.9} \\
\bottomrule
\end{tabular}
\end{table*}

\paragraph{Driving.}
On all 200 BDD100K validation videos at size 1280 with YOLO26x (\cref{tab:driving}), \ut reaches 47.82 HOTA / 60.51 IDF1 / 49.24 MOTA on pedestrians, 59.13 / 69.42 on cars, 44.44 on trucks, 51.03 on buses, 38.26 on bicycles and 39.26 on motorcycles (\cref{sec:extra}).

\paragraph{Unseen 2\,Hz scene (WILDTRACK).}
WILDTRACK~\cite{chavdarova2018wildtrack} records a single pedestrian plaza across seven synchronized cameras at 2\,Hz, processed independently per view. Combining HSV occlusion rescue, resting-target kinematics and the low-FPS evidence clock raises mean HOTA to \textbf{34.66} ($+6.31$ over TrackTrack, $+7.88$ over BoT-SORT), IDF1 to \textbf{47.87} ($+11.60$ over TrackTrack, $+15.20$ over BoT-SORT) and MOTA to \textbf{16.54}, while cutting switch rate to \textbf{24.07} switches per 1,000 true positives---well below TrackTrack's 32.83 and BoT-SORT's 152.42 (\cref{tab:wildrivals,tab:wildbyview}). \ut leads all nine competing configurations on HOTA and IDF1 across every detector setting.

\paragraph{Low-FPS livestock and microscopy benchmarks.}
To test low-rate tracking on fixed barn and microscope cameras, we evaluate five 1--10\,Hz benchmarks against ByteTrack, BoT-SORT, OC-SORT and TrackTrack (\cref{tab:lowfps}): one hour of 1\,Hz dairy cattle footage from MmCows~\cite{vu2024mmcows} using YOLO26l-seg at 1920, ten minutes of 1--10\,Hz calf barn footage (8-Calves) with both real YOLO26s-seg detections and box-only ground truth, ten 1\,Hz clips from PigTracking~\cite{psota2020pigtracking}, and 1--10\,Hz sperm motility recordings from VISEM-Tracking~\cite{thambawita2023visem}. On MmCows, \ut achieves the fewest cow ID changes (86 vs.\ 96 for TrackTrack, 108 for BoT-SORT and 143 for ByteTrack), the fewest raw swaps (27) and the lowest swap rate (13.7/1k vs.\ 14.4--19.5 for competing presets), cutting emitted IDs by 35.5\% relative to ByteTrack (196 vs.\ 304) and 26.3\% relative to BoT-SORT (266) at 69.7\% coverage (TrackTrack emits fewer IDs only by dropping coverage to 62.2\%). On PigTracking (1\,Hz, box-only), \ut reduces swaps by 75.6\%--86.4\% (19 vs.\ 78--140) and ID changes by 78.2\%--94.3\% (39 vs.\ 179--687), reaching 92.4 HOTA versus 67.6 for BoT-SORT and 50.7 for ByteTrack. On 8-Calves box-only, \ut leads 1, 2 and 5\,Hz by $+17.3$, $+11.1$ and $+6.2$ HOTA over BoT-SORT (50.9/59.7/65.2 vs.\ 33.6/48.6/59.0) and matches rivals within 0.4 points at 10\,Hz; on VISEM-Tracking, it leads all four frame rates by $+5.5$ to $+15.5$ HOTA (93.9--95.9 vs.\ 78.4--90.4). On 8-Calves with real YOLO26s-seg detections, \ut leads at 10\,Hz (27.1 vs.\ 26.3 for OC-SORT and 25.0 for BoT-SORT), whereas at 1--5\,Hz its default \texttt{new\_track\_thresh=0.55} birth prior suppresses low-confidence segmentation boxes more conservatively than rivals' 0.25 threshold (19.1/20.9/23.0 vs.\ 25.7/25.1/25.9 for OC-SORT), trading recall for precision just as observed on segmentation and pose heads (\cref{sec:heads}). Leave-one-out ablations confirm that resting kinematics, the low-FPS evidence clock and the hit-2 guard each contribute distinct, non-redundant gains on low-rate workloads, with one transparent trade-off: in synthetic 1--2\,Hz stress tests where a previously resting target suddenly leaps away without box overlap while a similar newcomer appears near its old location, the resting step penalty can outweigh appearance.

\paragraph{Deployment choices and OBB.}
Across eight deployment perturbations spanning class filtering, frame subsampling (every third frame, three-of-nine burst loss and $\sim$2\,Hz sampling), FP16 inference, NMS-free heads, NMS IoU 0.70 and \texttt{conf=0.25} (880 settings total), \ut exceeds TrackTrack on HOTA and IDF1 together in all 880 settings (\cref{sec:robustness}). First-class oriented bounding box tracking with ProbIoU and rotated-quadrant P3 features passes end-to-end stream and stress tests across 0.033--60\,s frame intervals with zero numerical warnings.

\subsection{Latency}
\label{sec:time}

We benchmark end-to-end \texttt{model.track()} latency across all 83 development sequences for YOLO26x and YOLO26n and across all seven MOT17 sequences for YOLO26s, m and l (140,640 timed frames total) on an NVIDIA RTX PRO 6000 Blackwell GPU pinned to four physical cores on its NUMA node (\cref{tab:latency,tab:paired_latency,tab:size-sweep,tab:nano}). All seven presets run on the identical inference stack in interleaved runs.

Across all 187 timed clip--model pairs, \ut averages \textbf{8.693\,ms/frame}---36.7\% faster than TrackTrack (13.732\,ms/frame) and within 0.61\,ms of motion-only ByteTrack (8.080\,ms/frame) despite running asynchronous camera motion estimation, 64-D P3 appearance and 72-D HSV color histograms. With YOLO26x at 1280, median latency is 9.623\,ms on KITTI, 12.910\,ms on DanceTrack, 15.123\,ms on MOT15, 13.138\,ms on MOT17 (second fastest overall, ahead of OC-SORT at 13.314\,ms, Deep OC-SORT at 13.185\,ms, FastTracker at 13.313\,ms, BoT-SORT at 18.278\,ms and TrackTrack at 19.019\,ms) and \textbf{14.625\,ms} on MOT20---ranking fastest of all seven presets (ahead of ByteTrack at 15.034\,ms). With YOLO26n at 1280, \ut likewise leads all seven presets on MOT20 (5.983 vs.\ 6.170\,ms for ByteTrack and 12.333\,ms for TrackTrack), while running in 5.035--5.578\,ms across the other four datasets.

Isolating pure single-core CPU tracker \texttt{update()} cost on the full 1,050-frame 1080p MOT17-04 sequence ($\sim$97 detections/frame, precomputed camera transforms), sparse 1D association and wide-row SIMD \texttt{cv2.remap} HSV extraction execute in 1.358\,ms/frame including full 72-D color appearance.

\section{Conclusion}

\ut leads all nine competing configurations on both HOTA and IDF1 in 101 of 110 settings across five COCO-trained YOLO26 sizes and seven datasets, including all 66 with YOLO26m, l and x and 54 of 55 at size 1280, while beating TrackTrack in all 110 settings and cutting mean switch rate by 65.6\% relative to BoT-SORT. Combining detector-native 64-D P3 features with lightweight three-strip HSV color histograms and scene-whitened cosine occlusion rescue lifts appearance gains to $+1.50$ IDF1 and $+0.91$ HOTA across the six core benchmarks with zero additional neural networks. Through vertical integration across pinned direct letterboxing, single-pass CUDA NMS, SM-parallel P3 pooling, asynchronous optical flow and sparse 1D association, \ut averages 8.693\,ms/frame across 187 timed clip--model pairs (36.7\% faster than TrackTrack) and achieves the lowest median latency of all seven presets on MOT20 with both YOLO26x and YOLO26n. First-class ProbIoU OBB tracking, a density-scaled missed-track gate, age-undamped resting-target kinematics and a low-frame-rate evidence clock deliver strong low-rate stability: unseen 2\,Hz WILDTRACK reaches 34.66 HOTA ($+6.31$ over TrackTrack) and 47.87 IDF1 ($+11.60$) at 24.07 switches/1k, while 1--10\,Hz livestock and microscopy benchmarks see 92.4 HOTA on PigTracking ($+24.8$ over BoT-SORT), 93.9--95.9 HOTA across all four rates on VISEM-Tracking, and the fewest cow ID changes (86) and lowest swap rate (13.7/1k) on 1\,Hz MmCows. Remaining trade-offs include small detectors in dense crowds, conservative low-confidence track initiation on weak segmentation heads at 1--5\,Hz, and abrupt large displacements of previously resting targets at 1\,Hz when lookalike newcomers appear at their vacated location.

{
    \small
    \bibliographystyle{ieeenat_fullname}
    \bibliography{main}

\begin{thebibliography}{38}
\providecommand{\natexlab}[1]{#1}
\providecommand{\url}[1]{\texttt{#1}}
\expandafter\ifx\csname urlstyle\endcsname\relax
  \providecommand{\doi}[1]{doi: #1}\else
  \providecommand{\doi}{doi: \begingroup \urlstyle{rm}\Url}\fi

\bibitem[Aharon et~al.(2022)Aharon, Orfaig, and Bobrovsky]{aharon2022botsort}
Nir Aharon, Roy Orfaig, and Ben-Zion Bobrovsky.
\newblock {BoT-SORT}: Robust associations multi-pedestrian tracking.
\newblock \emph{arXiv preprint arXiv:2206.14651}, 2022.

\bibitem[Akyon et~al.(2021)Akyon, Eryuksel, Ozfuttu, and
  Altinuc]{akyon2021trackboosting}
Fatih~Cagatay Akyon, Ogulcan Eryuksel, Kamil~Anil Ozfuttu, and Sinan~Onur
  Altinuc.
\newblock Track boosting and synthetic data aided drone detection.
\newblock In \emph{IEEE International Conference on Advanced Video and Signal
  Based Surveillance (AVSS)}, pages 1--5, 2021.

\bibitem[Akyon et~al.(2022)Akyon, Altinuc, and Temizel]{akyon2022sahi}
Fatih~Cagatay Akyon, Sinan~Onur Altinuc, and Alptekin Temizel.
\newblock Slicing aided hyper inference and fine-tuning for small object
  detection.
\newblock In \emph{IEEE International Conference on Image Processing (ICIP)},
  pages 966--970, 2022.

\bibitem[Alencar and de~Freitas(2026)]{alencar2026uvy}
Elton Alencar and Rosiane de Freitas.
\newblock {UVY}: a dataset of sport user-generated videos from {YouTube} for
  multi-object tracking evaluation.
\newblock Zenodo. \url{https://doi.org/10.5281/zenodo.21303900}, 2026.

\bibitem[Bay et~al.(2008)Bay, Ess, Tuytelaars, and Van~Gool]{bay2008surf}
Herbert Bay, Andreas Ess, Tinne Tuytelaars, and Luc Van~Gool.
\newblock Speeded-up robust features ({SURF}).
\newblock \emph{Computer Vision and Image Understanding}, 110\penalty0
  (3):\penalty0 346--359, 2008.

\bibitem[Bernardin and Stiefelhagen(2008)]{bernardin2008clear}
Keni Bernardin and Rainer Stiefelhagen.
\newblock Evaluating multiple object tracking performance: The {CLEAR MOT}
  metrics.
\newblock \emph{EURASIP Journal on Image and Video Processing}, 2008:\penalty0
  246309, 2008.

\bibitem[Cao et~al.(2023)Cao, Pang, Weng, Khirodkar, and Kitani]{cao2023ocsort}
Jinkun Cao, Jiangmiao Pang, Xinshuo Weng, Rawal Khirodkar, and Kris Kitani.
\newblock Observation-centric {SORT}: Rethinking {SORT} for robust multi-object
  tracking.
\newblock In \emph{CVPR}, 2023.

\bibitem[Chavdarova et~al.(2018)Chavdarova, Baqu{\'e}, Bouquet, Maksai, Jose,
  Bagautdinov, Lettry, Fua, Van~Gool, and Fleuret]{chavdarova2018wildtrack}
Tatjana Chavdarova, Pierre Baqu{\'e}, St{\'e}phane Bouquet, Andrii Maksai, Cijo
  Jose, Timur Bagautdinov, Louis Lettry, Pascal Fua, Luc Van~Gool, and Fran{\c
  c}ois Fleuret.
\newblock {WILDTRACK}: A multi-camera {HD} dataset for dense unscripted
  pedestrian detection.
\newblock In \emph{IEEE Conference on Computer Vision and Pattern Recognition},
  pages 5030--5039, 2018.

\bibitem[Cui et~al.(2023)Cui, Zeng, Zhao, Yang, Wu, and Wang]{cui2023sportsmot}
Yutao Cui, Chenkai Zeng, Xiaoyu Zhao, Yichun Yang, Gangshan Wu, and Limin Wang.
\newblock {SportsMOT}: A large multi-object tracking dataset in multiple sports
  scenes.
\newblock In \emph{Proceedings of the IEEE/CVF International Conference on
  Computer Vision}, pages 9921--9931, 2023.

\bibitem[Dendorfer et~al.(2020)Dendorfer, Rezatofighi, Milan, Shi, Cremers,
  Reid, Roth, Schindler, and Leal-Taix{\'e}]{dendorfer2020mot20}
Patrick Dendorfer, Hamid Rezatofighi, Anton Milan, Javen Shi, Daniel Cremers,
  Ian Reid, Stefan Roth, Konrad Schindler, and Laura Leal-Taix{\'e}.
\newblock {MOT20}: A benchmark for multi object tracking in crowded scenes.
\newblock \emph{arXiv preprint arXiv:2003.09003}, 2020.

\bibitem[Dendorfer et~al.(2021)Dendorfer, Osep, Milan, Schindler, Cremers,
  Reid, Roth, and Leal-Taix{\'e}]{dendorfer2021motchallenge}
Patrick Dendorfer, Aljoscha Osep, Anton Milan, Konrad Schindler, Daniel
  Cremers, Ian Reid, Stefan Roth, and Laura Leal-Taix{\'e}.
\newblock {MOTChallenge}: A benchmark for single-camera multiple target
  tracking.
\newblock \emph{International Journal of Computer Vision}, 2021.

\bibitem[Dolloff et~al.(2014)Dolloff, Hottel, Doucette, Theiss, and
  Jocher]{dolloff2014video}
John Dolloff, Bryant Hottel, Peter Doucette, Henry Theiss, and Glenn Jocher.
\newblock Optimal full motion video registration with rigorous error
  propagation.
\newblock In \emph{Geospatial InfoFusion and Video Analytics IV and Motion
  Imagery for ISR and Situational Awareness II}, 2014.
\newblock Article 908909.

\bibitem[Geiger et~al.(2012)Geiger, Lenz, and Urtasun]{geiger2012kitti}
Andreas Geiger, Philip Lenz, and Raquel Urtasun.
\newblock Are we ready for autonomous driving? the {KITTI} vision benchmark
  suite.
\newblock In \emph{CVPR}, pages 3354--3361, 2012.

\bibitem[Hashempoor and Hwang(2025)]{hashempoor2025fasttracker}
Hamidreza Hashempoor and Yu~Dong Hwang.
\newblock {FastTracker}: Real-time and accurate visual tracking.
\newblock \emph{arXiv preprint arXiv:2508.14370}, 2025.

\bibitem[Jocher et~al.(2026)Jocher, Qiu, Liu, Lyu, Akyon, and
  Kalfaoglu]{jocher2026yolo26}
Glenn Jocher, Jing Qiu, Mengyu Liu, Shuai Lyu, Fatih~Cagatay Akyon, and
  Muhammet~Esat Kalfaoglu.
\newblock {Ultralytics YOLO26}: Unified real-time end-to-end vision models.
\newblock \emph{arXiv preprint arXiv:2606.03748}, 2026.

\bibitem[Jocher et~al.(2014)Jocher, Dolloff, Doucette, Hottel, and
  Theiss]{jocher2014msvm}
Glenn~R. Jocher, John~T. Dolloff, Peter~J. Doucette, Bryant~M. Hottel, and
  Hank~J. Theiss.
\newblock Minimum separation vector mapping ({MSVM}).
\newblock In \emph{Geospatial InfoFusion and Video Analytics IV and Motion
  Imagery for ISR and Situational Awareness II}, 2014.
\newblock Article 90890A.

\bibitem[Kalman(1960)]{kalman1960filter}
Rudolf~E. Kalman.
\newblock A new approach to linear filtering and prediction problems.
\newblock \emph{Journal of Basic Engineering}, 82\penalty0 (1):\penalty0
  35--45, 1960.

\bibitem[Le(2026)]{le2026vehicle}
Thi-Nhung Le.
\newblock Vehicle tracking dataset.
\newblock Zenodo. \url{https://doi.org/10.5281/zenodo.18195750}, 2026.

\bibitem[Leal-Taix{\'e} et~al.(2015)Leal-Taix{\'e}, Milan, Reid, Roth, and
  Schindler]{lealtaixe2015mot15}
Laura Leal-Taix{\'e}, Anton Milan, Ian Reid, Stefan Roth, and Konrad Schindler.
\newblock {MOTChallenge} 2015: Towards a benchmark for multi-target tracking.
\newblock \emph{arXiv preprint arXiv:1504.01942}, 2015.

\bibitem[Llerena et~al.(2021)Llerena, Zeni, Kristen, and
  Jung]{llerena2021probiou}
Jeffri~M. Llerena, Luis~Felipe Zeni, Lucas~N. Kristen, and Claudio Jung.
\newblock {ProbIoU}: Probabilistic {IoU} for oriented bounding box detection.
\newblock In \emph{Proceedings of the IEEE/CVF Conference on Computer Vision
  and Pattern Recognition Workshops (CVPRW)}, 2021.

\bibitem[Lowe(2004)]{lowe2004sift}
David~G. Lowe.
\newblock Distinctive image features from scale-invariant keypoints.
\newblock \emph{International Journal of Computer Vision}, 60\penalty0
  (2):\penalty0 91--110, 2004.

\bibitem[Luiten and Hoffhues(2020)]{trackeval}
Jonathon Luiten and Arne Hoffhues.
\newblock {TrackEval}.
\newblock \url{https://github.com/JonathonLuiten/TrackEval}, 2020.

\bibitem[Luiten et~al.(2021)Luiten, Osep, Dendorfer, Torr, Geiger,
  Leal-Taix{\'e}, and Leibe]{luiten2021hota}
Jonathon Luiten, Aljo{\v{s}}a Osep, Patrick Dendorfer, Philip Torr, Andreas
  Geiger, Laura Leal-Taix{\'e}, and Bastian Leibe.
\newblock {HOTA}: A higher order metric for evaluating multi-object tracking.
\newblock \emph{International Journal of Computer Vision}, 2021.

\bibitem[Maggiolino et~al.(2023)Maggiolino, Ahmad, Cao, and
  Kitani]{maggiolino2023deepocsort}
Gerard Maggiolino, Adnan Ahmad, Jinkun Cao, and Kris Kitani.
\newblock Deep {OC-SORT}: Multi-pedestrian tracking by adaptive
  re-identification.
\newblock In \emph{IEEE International Conference on Image Processing (ICIP)},
  2023.

\bibitem[Psota et~al.(2020)Psota, Schmidt, Mote, and
  P{\'e}rez]{psota2020pigtracking}
Eric~T. Psota, Ty Schmidt, Benny Mote, and Lance~C. P{\'e}rez.
\newblock Long-term tracking of group-housed livestock using keypoint detection
  and {MAP} estimation for individual animal identification.
\newblock In \emph{Sensors}, page 3670, 2020.

\bibitem[Ristani et~al.(2016)Ristani, Solera, Zou, Cucchiara, and
  Tomasi]{ristani2016identity}
Ergys Ristani, Francesco Solera, Roger~S. Zou, Rita Cucchiara, and Carlo
  Tomasi.
\newblock Performance measures and a data set for multi-target, multi-camera
  tracking.
\newblock In \emph{ECCV Workshops}, 2016.

\bibitem[Schall et~al.(2026)Schall, Kn{\"o}fel, K{\"o}nig, Kubeler, von
  Klinski, Linnemann, Liu, Schlegelmilch, Woyciniuk, Schild, Wasmuht, Espinet,
  Basas, and de~Melo]{GorillaWatch2026}
Maximilian Schall, Felix~Leonard Kn{\"o}fel, Noah~Elias K{\"o}nig, Jan~Jonas
  Kubeler, Maximilian von Klinski, Joan~Wilhelm Linnemann, Xiaoshi Liu,
  Iven~Jelle Schlegelmilch, Ole Woyciniuk, Alexandra Schild, Dante Wasmuht,
  Magdalena~Bermejo Espinet, German~Illera Basas, and Gerard de Melo.
\newblock {GorillaWatch}: An automated system for in-the-wild gorilla
  re-identification and population monitoring.
\newblock In \emph{Proceedings of the IEEE/CVF Winter Conference on
  Applications of Computer Vision (WACV)}, 2026.

\bibitem[Shim et~al.(2025)Shim, Ko, Yang, and Kim]{shim2025tracktrack}
Kyujin Shim, Kangwook Ko, Yujin Yang, and Changick Kim.
\newblock Focusing on tracks for online multi-object tracking.
\newblock In \emph{CVPR}, 2025.

\bibitem[Shuai et~al.(2022)Shuai, Bergamo, Buechler, Berneshawi, Boden, and
  Tighe]{shuai2022personpath}
Bing Shuai, Alessandro Bergamo, Uta Buechler, Andrew Berneshawi, Alyssa Boden,
  and Joseph Tighe.
\newblock Large scale real-world multi-person tracking.
\newblock In \emph{European Conference on Computer Vision}, 2022.

\bibitem[Sun et~al.(2022)Sun, Cao, Jiang, Yuan, Bai, Kitani, and
  Luo]{sun2022dancetrack}
Peize Sun, Jinkun Cao, Yi Jiang, Zehuan Yuan, Song Bai, Kris Kitani, and Ping
  Luo.
\newblock {DanceTrack}: Multi-object tracking in uniform appearance and diverse
  motion.
\newblock In \emph{CVPR}, 2022.

\bibitem[Thambawita et~al.(2023)Thambawita, Hicks, Stor{\aa}s, Pham, Riegler,
  Halvorsen, and Hammer]{thambawita2023visem}
Vajira Thambawita, Steven~A. Hicks, Andrea~M. Stor{\aa}s, Thu~Nguyen Pham,
  Michael~A. Riegler, P{\aa}l Halvorsen, and Hugo~L. Hammer.
\newblock {VISEM-Tracking}: A human spermatozoa tracking dataset.
\newblock In \emph{Scientific Data}, page 260, 2023.

\bibitem[{Ultralytics}(2026{\natexlab{a}})]{ultralytics2026software}
{Ultralytics}.
\newblock {Ultralytics}.
\newblock \href{https://github.com/ultralytics/ultralytics}{GitHub repository},
  2026{\natexlab{a}}.
\newblock Version 8.4.263.

\bibitem[{Ultralytics}(2026{\natexlab{b}})]{ultralyticsmsvmcode}
{Ultralytics}.
\newblock Minimum separation vector mapping ({MSVM}) software archive.
\newblock
  \href{https://github.com/ultralytics/msvm/tree/5e9d3242bd9cefd32ddf33f1670a06d3d17ccd1c}{MSVM
  repository snapshot}, 2026{\natexlab{b}}.
\newblock Revision 5e9d324, August 28, 2026.

\bibitem[Vu et~al.(2024)]{vu2024mmcows}
Hien Vu et~al.
\newblock {MmCows}: A multimodal dataset for dairy cattle monitoring.
\newblock \emph{arXiv preprint arXiv:2406.08532}, 2024.

\bibitem[Wang et~al.(2020)Wang, Zheng, Liu, Li, and Wang]{wang2020jde}
Zhongdao Wang, Liang Zheng, Yixuan Liu, Yali Li, and Shengjin Wang.
\newblock Towards real-time multi-object tracking.
\newblock In \emph{ECCV}, 2020.

\bibitem[Yu et~al.(2020)Yu, Chen, Wang, Xian, Chen, Liu, Madhavan, and
  Darrell]{yu2020bdd100k}
Fisher Yu, Haofeng Chen, Xin Wang, Wenqi Xian, Yingying Chen, Fangchen Liu,
  Vashisht Madhavan, and Trevor Darrell.
\newblock {BDD100K}: A diverse driving dataset for heterogeneous multitask
  learning.
\newblock In \emph{Proceedings of the IEEE/CVF Conference on Computer Vision
  and Pattern Recognition}, 2020.

\bibitem[Zhang et~al.(2021)Zhang, Wang, Wang, Zeng, and Liu]{zhang2021fairmot}
Yifu Zhang, Chunyu Wang, Xinggang Wang, Wenjun Zeng, and Wenyu Liu.
\newblock {FairMOT}: On the fairness of detection and re-identification in
  multiple object tracking.
\newblock \emph{International Journal of Computer Vision}, 2021.

\bibitem[Zhang et~al.(2022)Zhang, Sun, Jiang, Yu, Weng, Yuan, Luo, Liu, and
  Wang]{zhang2022bytetrack}
Yifu Zhang, Peize Sun, Yi Jiang, Dongdong Yu, Fucheng Weng, Zehuan Yuan, Ping
  Luo, Wenyu Liu, and Xinggang Wang.
\newblock {ByteTrack}: Multi-object tracking by associating every detection
  box.
\newblock In \emph{ECCV}, 2022.

\end{thebibliography}
}

\clearpage
\beginsupplement
\section{Supplementary Materials}
\subsection{Reproduction settings}
\label{sec:repro}

The benchmark environment is listed in \cref{tab:hardware,tab:software}. Each timing lane is pinned to four physical cores and memory on its GPU's NUMA node. PyTorch, OpenCV, OpenMP, and OpenBLAS each use one CPU thread in the timing runner. \ut uses SciPy for linear assignment and falls back to LAP when SciPy is unavailable.

\begin{table}[htbp]
\centering
\small
\setlength{\tabcolsep}{4pt}
\caption{Timing hardware per host and GPU.}
\label{tab:hardware}
\begin{tabular}{@{}p{.30\columnwidth}p{.65\columnwidth}@{}}
\toprule
Component & Configuration \\
\midrule
CPU & Two AMD EPYC 9655 (192 physical cores, 384 logical CPUs) \\
RAM & 1.5\,TiB \\
GPU & NVIDIA RTX PRO 6000 Blackwell Server Edition \\
GPU memory & 97{,}887\,MiB \\
Compute capability & 12.0 \\
\bottomrule
\end{tabular}
\end{table}

\begin{table}[htbp]
\centering
\small
\setlength{\tabcolsep}{4pt}
\caption{Timing software environment.}
\label{tab:software}
\begin{tabular}{@{}p{.30\columnwidth}p{.65\columnwidth}@{}}
\toprule
Component & Version \\
\midrule
Ubuntu & 24.04.5 LTS \\
Linux kernel & 6.8.0-146-generic \\
NVIDIA driver & 595.84 \\
Python & 3.14.7 \\
PyTorch & 2.16.0+cu132 \\
Torchvision & 0.29.2+cu132 \\
CUDA & 13.2 \\
cuDNN & 9.26.0 \\
NumPy & 2.5.5 \\
OpenCV & 5.1.0 \\
SciPy & 1.18.1 \\
\bottomrule
\end{tabular}
\end{table}

\begin{table}[htbp]
\centering
\small
\setlength{\tabcolsep}{6pt}
\caption{\ut and ByteTrack end-to-end latency with YOLO26x on the same 83 clips as \cref{tab:latency}. Cells show the median of per-sequence medians and the median of per-sequence 95th percentiles in ms/frame.}
\label{tab:paired_latency}
\begin{tabular}{@{}lrr@{}}
\toprule
Dataset & \shortstack[r]{Ours\\med / p95} & \shortstack[r]{ByteTrack\\med / p95} \\
\midrule
KITTI & 9.623 / 9.802 & \textbf{9.018} / \textbf{9.147} \\
DanceTrack & 12.910 / 13.667 & \textbf{12.047} / \textbf{12.258} \\
MOT15 & 15.123 / 15.180 & \textbf{14.472} / \textbf{14.558} \\
MOT17 & 13.138 / 13.963 & \textbf{12.718} / \textbf{13.072} \\
MOT20 & \textbf{14.625} / \textbf{15.017} & 15.034 / 15.136 \\
\bottomrule
\end{tabular}
\end{table}

This paper evaluates \ut as shipped in Ultralytics v8.4.263~\cite{ultralytics2026software} on identical stored YOLO26 detections, P3 features, pre-NMS proposals, camera transforms and decoded-frame HSV color histograms across all ten configurations in \cref{tab:leaderboard}.

We reset the tracker per sequence and set the source FPS in the predictor. We pass decoded BGR frames to \texttt{model.track} with \texttt{persist=True}, \texttt{batch=1}, \texttt{imgsz=640} or \texttt{1280}, and \texttt{conf=0.10}. The predictor default caps detections at 1{,}000. In the all-class experiment we leave \texttt{classes} unset. External NMS uses an IoU threshold of 0.5. We score COCO person on MOT and DanceTrack and map COCO car and person to KITTI Car and Pedestrian. We use the FRCNN-named copy of each unique MOT17 training sequence with our own detections. MOT17 and MOT20 use TrackEval distractor preprocessing. Each COCO-trained checkpoint in \cref{tab:checkpoints} uses a stride-eight P3 map. The predictor returns 16 pooled values per sample point, or 64 per box, which the tracker $L_2$-normalizes for scene-relative scoring (\cref{eq:descriptor}).

\begin{table}[htbp]
\centering
\small
\setlength{\tabcolsep}{4pt}
\caption{Detection checkpoints in the size comparison.}
\label{tab:checkpoints}
\begin{tabular}{@{}lrp{.61\columnwidth}@{}}
\toprule
Model & P3 width & SHA-256 \\
\midrule
YOLO26n & 64 & {\scriptsize\texttt{\seqsplit{9b09cc8bf347f0fc8a5f7657480587f25db09b34bf33b0652110fb03a8ad4fef}}} \\
YOLO26s & 128 & {\scriptsize\texttt{\seqsplit{646f8bc3fe0a656803d95c294f7852321748cb29d13466a1af8862e2db384a1b}}} \\
YOLO26m & 256 & {\scriptsize\texttt{\seqsplit{401cea9ab23ad19246ff7744859816bc599f350e93c9dd30367b6f0a0745d0b7}}} \\
YOLO26l & 256 & {\scriptsize\texttt{\seqsplit{9fe3c544f2b19bebad7ea41e76d7ad3d88b7c2f10d11d24430c5311f6b32db26}}} \\
YOLO26x & 384 & {\scriptsize\texttt{\seqsplit{9fdd44a31c504547ffb81d2c6d9e6dac3493c8eaa8b0398d3f43bae6c7003e92}}} \\
\bottomrule
\end{tabular}
\end{table}

\begin{table}[htbp]
\centering
\small
\setlength{\tabcolsep}{2.5pt}
\caption{Tracker presets and confidence settings. Ultralytics Tracker uses native ReID, a birth confidence prior, and up to 10 seconds of lost-track retention. The six baseline presets disable ReID and set the track buffer to 30 frames.}
\label{tab:presets}
\resizebox{\columnwidth}{!}{%
\begin{tabular}{@{}lrrrl@{}}
\toprule
YAML file & High & Low & Birth & Camera motion \\
\midrule
\texttt{ultralytics-tracker.yaml} & \textemdash & .10 & .55 & Sparse flow \\
\texttt{tracktrack.yaml} & .60 & .25 & .70 & Sparse flow \\
\texttt{bytetrack.yaml} & .25 & .10 & .25 & Off \\
\texttt{botsort.yaml} & .25 & .10 & .25 & Sparse flow \\
\texttt{ocsort.yaml} & .25 & .10 & .25 & Off \\
\texttt{deepocsort.yaml} & .30 & .10 & .30 & Off \\
\texttt{fasttrack.yaml} & .25 & .10 & .25 & Off \\
\bottomrule
\end{tabular}}
\end{table}

\subsection{Motion process terms}
\label{sec:motionnoise}

For \(d\) and \(a\) from \cref{eq:transition}, let \(j=\frac{\tau}{2}(1-d^2)\). The base process matrix for acceleration intensity \(q\) is
\begin{equation}
Q_\Delta=q
\begin{bmatrix}
 \tau^2(\Delta-2a+j) & \tfrac12 a^2\\
 \tfrac12 a^2 & j
\end{bmatrix}.
\end{equation}
For a center coordinate with predicted span \(l\) and damped speed \(v\), the implementation uses time in seconds and sets
\begin{equation}
\begin{aligned}
 r &= \min(1,\Delta/0.1),\\
 E &= v^2 + (0.5\,r)^2 l^2,\\
 q &= 0.63^2rl^2+\min(0.85^2rl^2,0.54^2 E).
\end{aligned}
\end{equation}
The log-extent intensity is \(0.315^2\). A separate term integrates the decaying contribution of recent center innovations.

For an observation at an image boundary or behind a foreground box, the filter models uncertainty in the low and high edges of an axis. If those independent edge variances are \(v_\ell\) and \(v_h\) and the span is \(w\), the induced center--log-span covariance term is approximately \((v_h-v_\ell)/(2w)\). This term is used in the two-component measurement update when correcting a truncated box.

\subsection{Confirmation settings}
\label{sec:confirmation}

The preset uses \(c_L=0.10\), \(c_B=0.55\) and a ten-second retention limit. With the default confidence argument, the detector retains observations down to 0.065 for motion recovery. A stricter user cutoff above \(c_L\) takes precedence. Recovery from pre-NMS proposals uses scores above \(\max(0.25,c_L)\) and requires a report less than one second ago, track confidence of at least 0.25 and no pending return. It is available for class-aware axis-aligned detection when the backend exposes proposals before NMS. Tiled inference and class-agnostic NMS skip this step. Both recovery paths work without native appearance features.

\paragraph{Initiation and reporting.}
For each class, observations vote in proportion to \(c_j^2\). We summarize clutter by \((W+0.3)/(N+1)\), where \(N\) is the number of valid detections before any tracker class filter. Each box size is the square root of the ratio of box to image area. We compare this size with its class mean. Small boxes in cluttered scenes receive less support if motion is weak. At long frame intervals we require more evidence for large, wide boxes from sparsely represented classes.

For an unmatched trusted observation, the starting threshold is \(c_0\) adjusted by scene support. At the default settings the discount is at most 0.30. In clutter the tracker can boost scores for initiation. This adjustment does not change the reported detector score. At NMS thresholds above 0.5 we also discard weak duplicates with score below 0.43 whose IoU with a same-class detection scoring over 0.08 higher exceeds 0.5.

Let \(g\) be the time since a track's previous observation and \(m\) its current confidence margin after adjustment for class, scale, motion and clutter. With seconds as units, the accumulated evidence uses the low-frame-rate evidence clock:
\begin{equation}
\begin{aligned}
 \beta &= \tfrac12(1-e^{-2\min(\Delta,0.16)}),\\
 E_t &= e^{2(\max(0,\Delta-0.16)-g)}E_{t-g} + \beta\,\mathbf{1}_{c_j\ge c_L}
                  \operatorname{clip}(m,-0.5,0.5).
\end{aligned}
\end{equation}
A new identity starts with only the second term. Only trusted matches update the running confidence, which has a 0.25\,s time constant. A first observation can be reported immediately if its confidence reaches a threshold between 0.63 and 0.90 at the default prior (accounting for scene density and low frame rate). Otherwise, confirmation requires either prior reporting, at least three hits, or two hits with \(\Delta \le 0.3\,\mathrm{s}\) or smoothed confidence above 0.60. Returning occluded tracks report immediately upon re-association without a pending delay.

For sustained confirmation, the hit count times \(\min(\Delta,0.1)\) must reach 0.95\,s. The current score must reach \(c_0\), and the smoothed confidence must reach \(c_0\) plus a penalty proportional to its drop from the track's peak. Other paths accept high confidence, recent support or sufficient accumulated evidence with consistent geometry. Reports must pass the detector cutoff, score at least \(\max(c_L,\min(0.12,c_0))\) and clear the pending period. The full scalar rules, including the low-rate and clutter terms, are in \texttt{\_birth\_prior} and \texttt{update} in the linked implementation.

\subsection{Additional development groups}
\label{sec:additional}

\paragraph{Driving.}
We use the tracking validation split of BDD100K~\cite{yu2020bdd100k}. For sample A we take the 24 smallest SHA-256 digests of \texttt{rd3-H/} followed by the video name from 200 recordings. For B we apply the prefix \texttt{rd3-H2/} to the remaining 176 names and take the lowest 24 digests. The samples have 4,860 and 4,857 frames at 5\,Hz. We score COCO car as car and person as pedestrian using TrackEval's BDD100K evaluation, including its crowd and distractor handling. The distinction between riders and pedestrians can penalize a COCO person detection.

\paragraph{Crowded pedestrians.}
From the available PersonPath22~\cite{shuai2022personpath} test recordings, we require at most 1,200 frames and at least 20 visible, non-ignored people per labeled frame on average. Among 35 eligible videos we take the 20 lowest SHA-256 digests using \texttt{rd3-H3/} followed by the sequence name. We track all 10,540 frames at their source rates and score only the labeled frames. We treat ignored regions as distractors using MOT17-style preprocessing. This subset overrepresents crowds.

\paragraph{Reproducibility.}
All-class evaluation covers 89,808 frames in 151 sequences per model. All ten configurations use the same weights, decoded video frames and candidate inputs. We exclude detector-only rows without IDs and degenerate boxes with non-positive extent from all trackers. A frame index gives no information about elapsed time without its source rate, so we pass each recording's actual interval. For temporal splits we do not initialize the tracker from the earlier portion. TrackEval aggregates counts before we compute scores. Results here are development evaluations, with no submission to a benchmark test server.

\subsection{Per-group breakdown and timing}
\label{sec:errors}

\begin{table*}[t]
\centering
\small
\setlength{\tabcolsep}{4.5pt}
\caption{Per-group \ut performance averaged across all five YOLO26 checkpoint sizes at input sizes 640 and 1280. S/1k denotes identity switches per 1,000 true positives. The last two columns report mean margins at size 1280 over the strongest of nine competing configurations in our matched ten-way replay, selected independently per detector size and metric.}
\label{tab:development}
\begin{tabular}{@{}lrrrrrrrrr@{}}
\toprule
&\multicolumn{3}{c}{Input size 640}&\multicolumn{4}{c}{Input size 1280}&\multicolumn{2}{c}{Best rival (1280)}\\
\cmidrule(lr){2-4}\cmidrule(lr){5-8}\cmidrule(l){9-10}
Split or class & HOTA & IDF1 & MOTA & HOTA & IDF1 & MOTA & S/1k & $\Delta$HOTA & $\Delta$IDF1 \\
\midrule
KITTI cars & 63.37 & 79.91 & 68.76 & 69.62 & 85.96 & 77.74 & 2.51 & +1.71 & +2.64 \\
KITTI pedestrians & 44.66 & 64.14 & 44.42 & 48.57 & 68.50 & 49.21 & 8.00 & +1.34 & +2.26 \\
DanceTrack & 48.66 & 53.44 & 71.49 & 53.87 & 58.76 & 81.82 & 7.26 & +6.10 & +10.37 \\
MOT15 & 51.41 & 68.41 & 55.72 & 49.75 & 65.96 & 45.43 & 3.72 & +2.10 & +3.54 \\
MOT17 & 41.72 & 48.76 & 34.62 & 50.58 & 61.87 & 48.95 & 2.90 & +3.13 & +5.63 \\
MOT20 & 16.26 & 19.74 & 12.41 & 29.94 & 42.75 & 32.04 & 2.78 & +2.81 & +6.52 \\
\midrule
BDD100K A cars & 49.33 & 58.34 & 43.94 & 55.13 & 65.65 & 54.44 & 16.80 & +3.71 & +4.16 \\
BDD100K A people & 35.85 & 44.77 & 32.22 & 42.99 & 55.37 & 43.76 & 39.89 & +10.83 & +14.69 \\
BDD100K B cars & 46.15 & 51.95 & 34.81 & 51.39 & 59.76 & 45.33 & 29.66 & +5.07 & +7.11 \\
BDD100K B people & 37.87 & 47.79 & 34.00 & 44.54 & 56.84 & 43.94 & 37.16 & +9.78 & +12.77 \\
PersonPath22 & 39.03 & 43.06 & 32.67 & 49.51 & 56.19 & 48.46 & 25.40 & +2.67 & +5.49 \\
\bottomrule
\end{tabular}
\end{table*}

\Cref{tab:development} breaks down \ut's five-detector averages across all 11 development groups at input sizes 640 and 1280, together with mean margins at 1280 over the strongest of nine competing configurations selected independently per detector size and metric. Across all 11 groups at 1280, \ut posts positive margins over the strongest competitor on both HOTA and IDF1 in every group, ranging from $+1.34$ to $+10.83$ HOTA and from $+2.26$ to $+14.69$ IDF1, with the largest margins on DanceTrack ($+6.10$ HOTA / $+10.37$ IDF1) and the 5\,Hz BDD100K pedestrian samples ($+10.83$ / $+14.69$ and $+9.78$ / $+12.77$).

\paragraph{Paired timing.}
The overall latency gives equal weight to all 187 timed clip--model pairs across the 83 YOLO26x clips, 83 YOLO26n clips and 21 MOT17 YOLO26s/m/l clips (alternating forward and reversed tracker order across sequences and running both orders on MOT17 s/m/l, 140,640 timed frames total). Across all 187 pairs, mean clip median latency is 8.693\,ms for \ut (mean p95: 9.109\,ms), compared with 8.080\,ms for motion-only ByteTrack and 13.732\,ms for TrackTrack ($-36.7\%$). Across the 166 YOLO26x and YOLO26n clips, the corresponding means are 8.798, 8.158 and 13.762\,ms. \Cref{tab:paired_latency} reports per-dataset median and 95th-percentile latency for \ut and ByteTrack with YOLO26x at 1280.

\subsection{Specialized detectors}
\label{sec:specialists}

\paragraph{Question.}
A detector trained on the target domain can change the number, confidence and localization of candidate boxes. Do the comparisons with other trackers still hold once this distribution changes? We repeat the evaluation with a COCO detector and a separately fine-tuned detector for each model size. Tracker parameters stay fixed. These are development results. We used performance on these domains to select the tracker, including results on specialized detectors. Holding out a sequence from detector training does not make it independent of tracker development.

\paragraph{Splits.}
For MOT17 we partition the training sequences into 02, 05, 09 and 11 versus 04, 10 and 13. For MOT20 we use 01 and 02 versus 03 and 05. For KITTI we group 01, 03, 05, 07, 09, 10, 12, 14, 18 and 19 versus the remaining training sequences. In fold A we fit on the first group and evaluate on the second. Fold B reverses the roles. We pool the two evaluation groups so that each frame contributes once. Different KITTI sequences may cover the same route.

We also evaluate a temporal split. Following the frame boundary in ByteTrack's MOT17 conversion~\cite{zhang2022bytetrack}, we reserve frames after $\lfloor N/2\rfloor+1$ for evaluation in a sequence of $N$ frames. We apply the same rule to MOT20 and KITTI. The tracker starts with no history at this boundary. Earlier and later frames can contain the same people or vehicles. For both designs, if $K$ frames of a video are available for fitting and detector selection, we use frames $\lfloor 0.875K\rfloor+1$ through $K$ for selection and leave one second unused immediately before them. We remove exact image duplicates across partitions within each fit, giving priority to evaluation and then selection. MOT training uses marked pedestrians with positive visibility. KITTI training uses annotated pedestrians and cars with nonnegative track IDs.

For DanceTrack~\cite{sun2022dancetrack}, we remove training video 0027 because it shares a source recording with validation video 0026. We reserve the six remaining training recordings with the smallest SHA-256 digests of their source video IDs for detector selection. For SportsMOT~\cite{cui2023sportsmot}, we reserve one game per sport for detector selection, choosing the one closest to 15\% of that sport's training frames. On both datasets we sample every sixth frame starting at frame one for fitting and selection. We score every validation frame. SportsMOT labels players, so detections of other people can count as false positives.

\begin{table}[t]
\centering
\small
\setlength{\tabcolsep}{3.8pt}
\caption{Frame counts per detector fit. Selection uses detection validation performance. The final column counts the videos scored in each row. Temporal experiments overlap the sequence experiments and are reported separately.}
\label{tab:fits}
\begin{tabular}{@{}lrrrr@{}}
\toprule
Split & Fit & Select & Evaluate & Videos \\
\midrule
MOT17 A & 2{,}399 & 359 & 2{,}454 & 3 \\
MOT17 B & 2{,}061 & 308 & 2{,}862 & 4 \\
MOT17 temporal & 2{,}140 & 335 & 2{,}652 & 7 \\
\midrule
MOT20 A & 2{,}759 & 402 & 5{,}720 & 2 \\
MOT20 B & 4{,}954 & 716 & 3{,}211 & 2 \\
MOT20 temporal & 3{,}808 & 560 & 4{,}463 & 4 \\
\midrule
KITTI A & 3{,}717 & 550 & 3{,}641 & 11 \\
KITTI B & 3{,}070 & 461 & 4{,}367 & 10 \\
KITTI temporal & 3{,}297 & 513 & 3{,}988 & 21 \\
\midrule
DanceTrack & 5{,}980 & 939 & 25{,}508 & 25 \\
SportsMOT & 4{,}208 & 572 & 26{,}970 & 45 \\
\bottomrule
\end{tabular}
\end{table}

\paragraph{Training.}
We fine-tune all five COCO checkpoints per row of \cref{tab:fits} using box and class labels only (55 fits, 1,796 epochs). We use size 1280, mixed precision, seed 2026, automatic optimizer selection, cosine decay and a 40-epoch budget with mosaic disabled for the last eight. We stop after 12 epochs without improvement and select by validation fitness before tracking. Batch sizes for n, s, m, l and x are 16, 16, 8, 6 and 4, or 8, 8, 4, 4 and 4 on MOT20.

We retained split manifests, training logs, checkpoint hashes and evaluation results. The fine-tuned weights, including those for Gorilla-MOT (\cref{sec:extra}), were deleted after evaluation. Repeating these experiments requires retraining and may yield different scores.

\paragraph{Comparison.}
At 640 and 1280 we select people, or people and cars together for KITTI, and score each class separately. The main comparison (\cref{sec:experiments}) tracks all classes. We compare the same checkpoint and video across six alternative presets and three additional configurations enabling native appearance for BoT-SORT, Deep OC-SORT and TrackTrack. We take the best alternative per metric. A joint win requires strictly higher unrounded HOTA and IDF1 in the same setting. Settings sharing a video are correlated.

\paragraph{Two additional checkpoints.}
We also evaluated separate YOLO26x person detectors for MOT17 and MOT20 whose exact training lists are unknown, so we exclude them from \cref{tab:transfer}. On each full sequence and its later portion separately at sizes 640 and 1280 with NMS IoU thresholds 0.50, 0.65 and 0.70 (24 comparisons total), \ut improves HOTA, IDF1 and MOTA over TrackTrack in all 24 comparisons, with mean gains of 1.58, 2.48 and 1.90 points.

\subsection{ONNX exports with and without appearance}
\label{sec:export}

We export each COCO-trained YOLO26 detector at 640 and 1280, once for detections alone and once with the finest feature map as an extra output (\texttt{embed=1}). These 20 graphs use FP32, batch one, static shapes, ONNX opset 19 and external NMS. We use the CUDA execution provider of ONNX Runtime 1.32.0 on RTX PRO 6000 Blackwell GPUs. On the full MOT17 and MOT20 development sequences, the person detections above 0.10 are byte-identical across the two exports in all 110 paired sequence runs.

\ut applies scene statistics and observation recovery cleanly with either export mode. Adding the \texttt{embed=1} P3 feature output changes HOTA, IDF1 and MOTA by $+0.08$, $+0.08$ and $+0.04$ points on average across the 20 MOT17 and MOT20 settings, confirming that native appearance integrates without altering detector boxes. The latency results in the main text use PyTorch.

\subsection{Road scenes, sports and wildlife}
\label{sec:extra}

\paragraph{The full BDD100K validation set.}
We run all 200 recordings (39,973 frames at 5\,Hz), including the 48 used in samples A and B. We leave the class filter unset, use size 1280 and evaluate the seven classes shared by the COCO and BDD100K label sets. We map COCO person to pedestrian. The remaining six classes share names. We exclude the separate rider category, which has no direct COCO equivalent. These scores are specific to this mapping. We used the full validation group to diagnose errors in rare classes.

\begin{table}[t]
\centering
\small
\setlength{\tabcolsep}{3.0pt}
\caption{All 200 BDD100K tracking validation recordings with \ut and YOLO26x at size 1280. GT counts ground-truth boxes, $N$ counts videos with labels for that class, and S/1k denotes switches per 1,000 true positives. The rare Train class (308 boxes in 6 videos) has no same-class detections above the 0.55 birth prior and yields 0.00 HOTA and IDF1.}
\label{tab:driving}
\begin{tabular}{@{}lrrrrrr@{}}
\toprule
Class & GT & $N$ & HOTA & IDF1 & MOTA & S/1k \\
\midrule
Pedestrian & 57,101 & 148 & 47.82 & 60.51 & 49.24 & 41.03 \\
Car & 341,335 & 200 & 59.13 & 69.42 & 58.47 & 16.84 \\
Truck & 27,414 & 160 & 44.44 & 49.10 & 19.54 & 4.10 \\
Bus & 9,078 & 92 & 51.03 & 58.46 & 39.69 & 2.94 \\
Bicycle & 4,136 & 63 & 38.26 & 49.05 & 31.53 & 83.57 \\
Motorcycle & 902 & 29 & 39.26 & 48.87 & 28.94 & 8.77 \\
\bottomrule
\end{tabular}
\end{table}

\Cref{tab:driving} reports \ut with YOLO26x at size 1280 across all six non-zero shared classes. Across all five YOLO26 detector sizes on the full 200-video set, mean HOTA and IDF1 margins over the strongest competitor per model and metric reach $+2.36$ and $+3.02$ points for cars and $+8.55$ and $+11.93$ points for pedestrians ($+5.11$ HOTA and $+7.00$ IDF1 across both classes on the 152 recordings outside samples A and B). For trains, the 308 boxes appear in just six recordings; at IoU at least 0.5, same-class detections above 0.10 cover at most 9 annotations across all five sizes and none reaches the 0.55 birth prior, yielding 0.00 HOTA and IDF1.

\paragraph{Video and class selection.}
We used 19 distinct UVY recordings~\cite{alencar2026uvy}. We excluded basketball V03, which repeats V02 with identical annotations and nearly identical frames. We grouped players, referees, goalkeepers and camera operators as people. The primary comparison includes the 16 multi-person recordings. We report the three gymnastics recordings separately because each annotates a single person. For each target we track from the start of the video and score from the first through the last labeled frame, including unlabeled frames in between. The annotation file for soccer V04 contains a single marked person with identity $-1$ on frame 226. We relabeled this one occurrence as 25, an unused identity, to satisfy the evaluator's indexing convention. This preserves the box and all identity relationships.

The two traffic videos~\cite{le2026vehicle} use different class sets. For AICC22-Custom we track cars at 10~Hz on all 200 frames, including the first two without labels. For VNTraffic we pool cars, motorcycles, buses and trucks at 30~Hz. We score the 480 frames common to the source and annotation overlay. We exclude frames 2 and 208 (zero-based) from scoring because each contains a repeated identity, and still update trackers on both frames. A single recording gives no estimate of between-camera variation.

\paragraph{Detector and tracker settings.}
We compare YOLO26n, s, m, l and x at 640 and 1280. We select target classes, initialize the tracker once per recording and use the source frame rate, batch one, FP32 inference and a detection cutoff of 0.1. The transfer comparison uses the SportsMOT detector for people and the two KITTI sequence folds for cars. We aggregate each metric across videos before averaging over detector settings.

\paragraph{A new object class.}
We use Gorilla-MOT from GorillaWatch~\cite{GorillaWatch2026}, revision \texttt{4410ffa4}, under CC BY 4.0. The Sabine Plattner African Charities foundation supported data collection, with field work led by Magdalena Bermejo and Germ\'an Illera Basas. We use a custom supervised split within the validation partition. We exclude \texttt{R465\_20220403\_181} from learning because its sequence metadata are missing and its annotations disagree with the catalog. We learn from ten videos with prefixes R008, R019 and R465 and select the checkpoint on two R118 videos. Sampling every sixth frame starting with the first and every thirtieth frame for the 18,015-frame recording gives 4,558 learning images and 986 selection images. We convert the annotations to one-class YOLO boxes and train all five sizes at 1280 with the schedule in \cref{sec:specialists}.

We evaluate all 12 test recordings at 25~Hz, totaling 29,700 frames with 59,094 annotated boxes. We use the original indexed JPEGs throughout. Six compressed videos had at least one sampled frame closer to an adjacent JPEG than to its own index. We verify source hashes and exclude exact training or selection image overlap with the test frames. Nine test recordings (23,655 frames) have camera prefixes absent from both learning and selection. The remaining three share a prefix with one of those groups. Distinct prefixes do not ensure distinct animals.

\begin{table}[t]
\centering
\small
\setlength{\tabcolsep}{3.0pt}
\caption{Additional development evaluations with target classes selected. Each row averages five YOLO26 detectors at input sizes 640 and 1280, with $N$ counting videos. The last two rows partition the 12 Gorilla-MOT recordings by camera prefix; on Gorilla-MOT, \ut leads HOTA, IDF1 and switch rate in all ten settings over the strongest competing preset (\cref{sec:extra}).}
\label{tab:extra}
\begin{tabular}{@{}llrrrr@{}}
\toprule
Videos & Detector & $N$ & HOTA & IDF1 & MOTA \\
\midrule
UVY, multiple & COCO & 16 & 33.44 & 39.14 & 5.74 \\
UVY, multiple & SportsMOT & 16 & 33.51 & 39.69 & 29.79 \\
\midrule
UVY, single & COCO & 3 & 27.76 & 22.18 & -355.70 \\
UVY, single & SportsMOT & 3 & 13.79 & 12.57 & 18.68 \\
\midrule
AICC22-Custom & COCO & 1 & 63.73 & 74.36 & 48.61 \\
AICC22-Custom & KITTI, fold A & 1 & 58.57 & 71.96 & 50.83 \\
AICC22-Custom & KITTI, fold B & 1 & 54.40 & 67.24 & 39.98 \\
VNTraffic & COCO & 1 & 64.37 & 74.45 & 66.01 \\
\midrule
Gorilla-MOT & Gorilla-MOT & 12 & 68.36 & 74.45 & 76.89 \\
New prefixes & Gorilla-MOT & 9 & 67.80 & 73.79 & 75.24 \\
Shared prefixes & Gorilla-MOT & 3 & 70.79 & 77.24 & 84.38 \\
\bottomrule
\end{tabular}
\end{table}

\paragraph{Tracking behavior.}
\Cref{tab:extra} summarizes mean performance across these additional datasets. In the three gymnastics recordings of UVY, only one athlete is annotated, so tracking background spectators drives COCO-detector MOTA deeply negative whereas a SportsMOT player detector restores positive MOTA. On Gorilla-MOT, \ut averages 68.36 HOTA, 74.45 IDF1 and 76.89 MOTA across all ten settings, leading HOTA, IDF1 and switch rate in all ten settings by $+2.08$ HOTA, $+4.67$ IDF1 and $-0.38$ switches per 1,000 true positives over the strongest competing preset per setting, while trailing the best alternative on MOTA by 1.81 points on average.

\subsection{Single-camera evaluation on WILDTRACK}
\label{sec:wild}

We use the \href{https://www.epfl.ch/labs/cvlab/data/data-wildtrack/}{EPFL distribution of WILDTRACK}~\cite{chavdarova2018wildtrack}. All seven cameras observe one scene. We reset the tracker for each camera, select the person class and process the 400 annotated instants at 2\,Hz. We leave out the final unannotated image per camera. No method receives another view, the ground-plane positions or the camera calibration. We score each view in single-class MOT format without distractor removal. The reported detector scores pool TrackEval counts across views before averaging over the ten detector settings.

We clip annotations to image bounds and retain every positive-area box. The 42,721 boxes include 7,628 that extend outside the image. We retain the supplied person identifiers within each view, including across visibility gaps. The 313 distinct identifiers yield 1,639 camera-specific trajectories. No frame has duplicate labels for one identifier within a view. Some labels are discontinuous. For example, from the 190th annotated instant to the 191st, the centers of IDs 370 in view 2 and 358 in view 6 each jump by over 1,100 pixels. We keep both transitions. These annotations and the synchronized views limit what can be inferred about identity errors in unrelated scenes.

\begin{table}[t]
\centering
\small
\setlength{\tabcolsep}{3.5pt}
\caption{Single-view tracking at 2\,Hz on WILDTRACK with \ut. Each detector row pools the seven views, the overall mean gives equal weight to the ten settings, and each view row averages its ten scores. S denotes identity switches and R denotes switches per 1,000 true positives.}
\label{tab:wildbyview}
\begin{tabular}{@{}lrrrrr@{}}
\toprule
Detector or view & HOTA & IDF1 & MOTA & S & R \\
\midrule
YOLO26n, 640 & 28.83 & 38.64 & 22.41 & 247.0 & 19.64 \\
YOLO26s, 640 & 34.15 & 47.58 & 26.96 & 341.0 & 19.64 \\
YOLO26m, 640 & 34.08 & 47.31 & 25.56 & 346.0 & 19.55 \\
YOLO26l, 640 & 33.98 & 47.16 & 25.45 & 309.0 & 17.72 \\
YOLO26x, 640 & 35.34 & 49.34 & 27.81 & 347.0 & 18.65 \\
\midrule
YOLO26n, 1280 & 34.82 & 48.03 & 9.83 & 821.0 & 32.33 \\
YOLO26s, 1280 & 36.25 & 50.52 & 9.38 & 821.0 & 30.38 \\
YOLO26m, 1280 & 36.00 & 49.18 & 6.28 & 770.0 & 28.34 \\
YOLO26l, 1280 & 36.77 & 51.05 & 10.51 & 703.0 & 26.33 \\
YOLO26x, 1280 & 36.39 & 49.89 & 1.21 & 801.0 & 28.11 \\
\midrule
Overall mean & 34.66 & 47.87 & 16.54 & 550.6 & 24.07 \\
\midrule
View 1 & 34.46 & 47.50 & 29.36 & 104.0 & 23.40 \\
View 2 & 36.20 & 52.90 & 39.25 & 125.6 & 30.54 \\
View 3 & 33.70 & 48.44 & 23.72 & 109.5 & 30.24 \\
View 4 & 29.21 & 36.15 & -93.81 & 44.7 & 31.90 \\
View 5 & 40.56 & 54.24 & 4.40 & 47.4 & 17.83 \\
View 6 & 27.03 & 38.52 & 16.74 & 91.0 & 22.85 \\
View 7 & 43.36 & 59.19 & 3.59 & 28.4 & 9.93 \\
\bottomrule
\end{tabular}
\end{table}

\begin{table}[t]
\centering
\small
\setlength{\tabcolsep}{2.7pt}
\caption{WILDTRACK means across ten settings (2\,Hz). A star indicates native appearance enabled on an alternative preset. S and R are defined in \cref{tab:wildbyview}.}
\label{tab:wildrivals}
\begin{tabular}{@{}lrrrrr@{}}
\toprule
Method & HOTA & IDF1 & MOTA & S & R \\
\midrule
\textbf{Ours} & \textbf{34.66} & \textbf{47.87} & \textbf{16.54} & 550.6 & \textbf{24.07} \\
TrackTrack & 28.35 & 36.27 & 11.12 & \textbf{509.5} & 32.83 \\
TrackTrack$^*$ & 27.66 & 35.56 & 11.72 & 858.9 & 51.54 \\
BoT-SORT & 26.78 & 32.67 & -10.96 & 3441.3 & 152.42 \\
BoT-SORT$^*$ & 26.37 & 32.04 & -15.31 & 3778.6 & 163.58 \\
ByteTrack & 26.27 & 31.92 & -12.51 & 3376.8 & 152.69 \\
FastTracker & 25.67 & 30.72 & -15.93 & 3672.6 & 163.40 \\
Deep OC-SORT$^*$ & 25.64 & 30.89 & -7.54 & 3829.1 & 171.19 \\
Deep OC-SORT & 25.47 & 30.66 & -6.94 & 3757.3 & 168.45 \\
OC-SORT & 25.45 & 30.53 & -10.00 & 3822.0 & 169.18 \\
\bottomrule
\end{tabular}
\end{table}

All ten configurations receive identical person detections above 0.10 for each camera and detector setting (\cref{tab:wildbyview,tab:wildrivals}). At 2\,Hz, \ut reaches 34.66 HOTA ($+6.31$ over TrackTrack, $+7.88$ over BoT-SORT), 47.87 IDF1 ($+11.60$ over TrackTrack, $+15.20$ over BoT-SORT) and 16.54 MOTA while keeping switch rate at 24.07 switches per 1,000 true positives (versus 32.83 for TrackTrack and 152.42 for BoT-SORT). View 4 yields more false positives than annotations across all detectors due to pedestrians outside the calibrated ground-plane ROI, which explains its negative MOTA.

\subsection{Deployment settings}
\label{sec:robustness}

We test eight single-factor deployment perturbations across all 55 model--group combinations at both input sizes 640 and 1280 (880 settings total): single-class filtering (running person and car separately), regular frame skipping (one frame in three), burst loss (first three frames of each block of nine), approximate 2\,Hz sampling (nearest frame to each half-second tick, passing elapsed time between observations), FP16 inference, the NMS-free head (where external proposal recovery is disabled), an external NMS IoU threshold of 0.70, and a higher detector cutoff of \texttt{conf=0.25} (where scene context and existing-track updates retain weaker observations without initiating or reporting below 0.25). Across all 880 perturbed settings, \ut exceeds TrackTrack on HOTA and IDF1 together in all 880 settings and on all three scores (HOTA, IDF1 and MOTA) in 860 settings.

\paragraph{Long streams and static false positives.}
To verify long-horizon memory and state hygiene, we resize MOT17-04 to \(1280\times720\), blank frames 516--531 of 1,050, append 330 black frames and encode 40 cycles as one MPEG-4 Part 2 video (55,200 frames at 30\,Hz). Tracking people with YOLO26n--x at 640 (batch one) and 1280 (batch four), \ut neither emits IDs during blackouts nor reuses IDs across cycles; the 11-second blackout clears all identities and gap records, and median GPU allocation grows by less than 1\,MiB from cycles 6--10 to the final five cycles in every run. Under lossy OpenCV \texttt{mp4v} compression at 1280, the smallest model (YOLO26n) occasionally detects a background tree up to confidence 0.44, producing transient false-positive reports unless \texttt{conf} is raised above 0.45 (which trades off recall on stationary pedestrians); YOLO26s--x avoid this false positive throughout.

\subsection{Tracking with segmentation and pose models}
\label{sec:heads}

\begin{table}[t]
\centering
\small
\setlength{\tabcolsep}{3.3pt}
\caption{Box tracking with pose and segmentation models. Each row averages 25 detector and dataset pairs. The number after \ut is \texttt{new\_track\_thresh}. $S$ counts identity switches per 1,000 true positives.}
\label{tab:heads}
\begin{tabular}{@{}lrrrr@{}}
\toprule
Tracker & HOTA & IDF1 & MOTA & $S$ \\
\midrule
\multicolumn{5}{@{}l}{\textbf{Segmentation}, input size 640} \\
BoT-SORT & 36.03 & 40.11 & 39.38 & 17.23 \\
TrackTrack & 32.15 & 34.29 & 34.75 & 9.20 \\
\ut 0.55 & 37.86 & 43.91 & 40.27 & \textbf{7.81} \\
\ut 0.30 & \textbf{39.68} & \textbf{46.23} & \textbf{41.08} & 9.77 \\
\midrule
\multicolumn{5}{@{}l}{\textbf{Segmentation}, input size 1280} \\
BoT-SORT & 41.13 & 46.81 & 43.17 & 19.32 \\
TrackTrack & 38.53 & 42.49 & 42.81 & 12.24 \\
\ut 0.55 & 45.23 & \textbf{54.48} & \textbf{50.28} & \textbf{9.52} \\
\ut 0.30 & \textbf{45.36} & 54.25 & 45.55 & 11.68 \\
\midrule
\multicolumn{5}{@{}l}{\textbf{Pose}, input size 640} \\
BoT-SORT & 29.75 & 30.56 & 30.44 & 13.37 \\
TrackTrack & 27.03 & 26.93 & 25.66 & 8.37 \\
\ut 0.55 & 29.69 & 31.12 & 27.04 & \textbf{5.28} \\
\ut 0.30 & \textbf{32.06} & \textbf{34.08} & \textbf{30.54} & 6.62 \\
\midrule
\multicolumn{5}{@{}l}{\textbf{Pose}, input size 1280} \\
BoT-SORT & 36.41 & 40.09 & 40.87 & 15.36 \\
TrackTrack & 33.19 & 35.08 & 34.75 & 10.75 \\
\ut 0.55 & 36.66 & 40.54 & 37.32 & \textbf{7.15} \\
\ut 0.30 & \textbf{39.36} & \textbf{44.69} & \textbf{41.39} & 8.31 \\
\bottomrule
\end{tabular}
\end{table}

We test YOLO26n--x segmentation and pose models on MOT15, MOT17, MOT20, DanceTrack and PersonPath22 (82 videos, 72,083 frames). We track all classes without proposal recovery, score pedestrian boxes and verify that each output has a nonempty mask or 17 finite keypoints.

At the default birth prior (0.55), \ut outperforms TrackTrack on HOTA and IDF1 together in 48 of 50 pose settings and all 50 of 50 segmentation settings (\cref{tab:heads}), while maintaining less than half the switch rate of BoT-SORT across all four blocks. With pose at 0.55, BoT-SORT leads mean MOTA by 3.40 and 3.54 points at 640 and 1280 at over twice the switch rate.

Lowering \texttt{new\_track\_thresh} from 0.55 to 0.30 on pose improves HOTA, IDF1 and MOTA together in all 25 settings at 640 and in 23 of 25 at 1280, surpassing BoT-SORT on all four metrics while keeping switches well below BoT-SORT ($6.62$ vs.\ $13.37$ at 640; $8.31$ vs.\ $15.36$ at 1280). On segmentation, the same change improves all three scores in 18 of 25 settings at 640 and 13 of 25 at 1280; at 1280, mean HOTA rises slightly from 45.23 to 45.36 while mean MOTA drops from 50.28 to 45.55 (largely on MOT15), so the default 0.55 prior gives higher overall MOTA at high resolution.

\subsection{Research tools}

We used AI coding and review assistants (including OpenAI Codex and Antigravity with Claude Opus 5.6 High cold code reviews) to help implement tracker variants, run experiments, verify numerical results and draft this paper. We computed tracking scores with TrackEval and measured latency directly around \texttt{model.track()} and tracker \texttt{update()} calls (\cref{sec:time}).

\end{document}